\PassOptionsToPackage{hyperfootnotes=false}{hyperref}
\documentclass{article}
\IfFileExists{microtype.sty}{\usepackage{microtype}}{}\usepackage{graphicx,booktabs}
\IfFileExists{xurl.sty}{\usepackage{xurl}}{}\usepackage{hyperref}

\usepackage[accepted]{icml2025}
\usepackage{amsmath,amssymb,amsthm}
\usepackage{iftex}
\ifXeTeX\usepackage{fontspec}\fi
\theoremstyle{plain}
\newtheorem{theorem}{Theorem}
\newtheorem{lemma}{Lemma}
\newtheorem{corollary}{Corollary}
\newtheorem{proposition}{Proposition}
\theoremstyle{definition}

\newtheorem{assumption}{Assumption}
\newcommand{\E}{\mathbb E}
\newcommand{\R}{\mathbb R}
\newcommand{\F}{\mathcal F}
\newcommand{\Var}{\operatorname{Var}}
\newcommand{\clip}{\operatorname{clip}}
\newcommand{\row}{\operatorname{row}}
\newcommand{\col}{\operatorname{col}}
\newcommand{\av}{\operatorname{avg}}
\newcommand{\ip}[2]{\langle #1,#2\rangle}
\newcommand{\norm}[1]{\lVert#1\rVert}
\newcommand{\recon}{\mathcal C}
\newcommand{\hist}{\mathcal H}
\newcommand{\one}{\mathbf 1}
\newcommand{\avgip}[2]{\langle #1,#2\rangle_{\rm av}}
\newcommand{\anorm}[1]{\lVert #1\rVert_{\rm av}}
\newcommand{\risk}{\mathcal R}
\newcommand{\EE}{\mathcal E}

\icmltitlerunning{Marc: Preserving Adaptive Updates with Limited Optimizer State}

\makeatletter\g@addto@macro\UrlBreaks{\do\a\do\b\do\c\do\d\do\e\do\f\do\0\do\1\do\2\do\3\do\4\do\5\do\6\do\7\do\8\do\9}\makeatother



\hypersetup{pdfsubject={Preprint on residual compression and adaptive optimization}}
\makeatletter
\renewcommand{\Notice@String}{Preprint.}
\makeatother
\begin{document}
\twocolumn[
\icmltitle{Marc: Preserving Adaptive Updates with Limited Optimizer State}
\begin{icmlauthorlist}
\icmlauthor{Kai Hu}{bisu}
\icmlauthor{Syed Sadaqat Ali Shah}{bisu}
\icmlauthor{Hua Huang}{cqupt}
\end{icmlauthorlist}
\icmlaffiliation{bisu}{Beijing International Studies University}
\icmlaffiliation{cqupt}{Chongqing University Of Posts And Telecommunications}
\icmlcorrespondingauthor{Kai Hu}{\href{mailto:2025110321@stu.bisu.edu.cn}{2025110321@stu.bisu.edu.cn}}
\icmlcorrespondingauthor{Syed Sadaqat Ali Shah}{\href{mailto:shah@bisu.edu.cn}{shah@bisu.edu.cn}}
\icmlcorrespondingauthor{Hua Huang}{\href{mailto:S251101018@std.cqupt.edu.cn}{S251101018@std.cqupt.edu.cn}}
\icmlkeywords{Adaptive optimization, optimizer state, residual compression, minimax approximation}
\vskip 0.2in
]
\printAffiliationsAndNotice{\raggedright}
\hypersetup{pdftitle={Marc: Preserving Adaptive Updates with Limited Optimizer State},pdfauthor={Kai Hu, Syed Sadaqat Ali Shah, Hua Huang}}
\begin{abstract}
How much of a dense adaptive update can an optimizer recover from a small state? We retain full momentum and compress the squared errors of its gradient predictions. For any linear summary, we characterize the innovation energies that the state determines exactly. Under local scale variation, the optimal worst-case error of a continuous $r$-dimensional encoding is governed to leading order by the first omitted eigenvalue. These results yield a family of normalized gains and a condition under which its row-and-column instance, Marc, attains the local minimax bound. With the gain fixed, residual compression reduces mean relative full-update error by $15.3\%$ compared with direct scale compression across 72 matrix--checkpoint pairs. In three paired 105M GPT runs, Marc achieves lower loss at the base learning rate than a locally optimal inverse-square rule. On Pythia-1B, Marc reduces peak allocation from $17.10$ to $13.34$~GiB with validation perplexity $16.447$ versus $16.441$ for AdamW.
Code is available at \href{https://github.com/FriendOfYishan/Marc/tree/main/marc}{\texttt{https://github.com/}\allowbreak\mbox{\texttt{FriendOfYishan/Marc/tree/main/marc}}}.
\end{abstract}
\section{Introduction}

AdamW stores two dense moments, at eight bytes per parameter in FP32 \citep{adam,adamw}. Factoring the second moment into row and column statistics saves memory \citep{shazeer18a}. Yet a small reconstruction error can substantially change an update when the denominator is near zero. This motivates our question.
\begin{quote}\centering\itshape
Given dense momentum, which scale information should a limited state retain, and how should it shape the next update?
\end{quote}

Momentum already predicts the next gradient coordinate by coordinate. We retain its square at full resolution and compress only the squared \emph{prediction errors}. The same residual summary then normalizes both the historical direction and the incoming correction.

\begin{figure}[t]
\centering
\setlength{\unitlength}{1pt}
\begin{picture}(205,41)
\put(4,12){\colorbox{blue!16}{\makebox(54,20){$M$}}}
\put(76,21){\makebox(0,0){$+$}}
\put(90,12){\colorbox{teal!24}{\makebox(6,20){$r$}}}
\put(117,21){\makebox(0,0){$+$}}
\put(131,18){\colorbox{teal!24}{\makebox(54,9){$c$}}}
\put(4,0){\makebox(60,9){$m\times n$}}
\put(77,0){\makebox(38,9){$m\times 1$}}
\put(131,0){\makebox(60,9){$1\times n$}}
\end{picture}
\caption{Recurrent state of Marc for an $m\times n$ matrix: dense momentum $M$ and row/column means $r,c$ of squared prediction errors.}
\label{fig:state}
\end{figure}
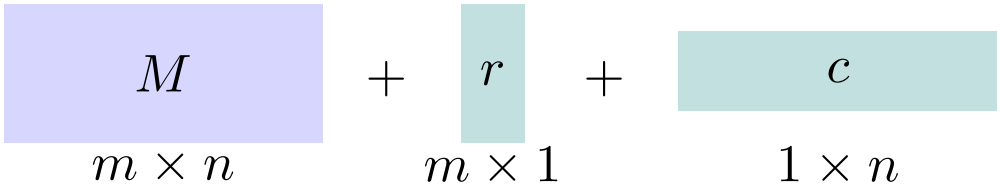

We study three questions and test each prediction in Section~\ref{sec:experiments}.

\paragraph{Which statistic should be compressed?}
With a common decay, the second moment decomposes into squared momentum and accumulated prediction errors \citep{zhou2026hiddenratio}. Section~\ref{sec:residual} derives the sharp uniform coefficient on squared momentum for unequal decays. At standard AdamW decays this coefficient is only $0.01892$. We therefore define a scale proxy that retains squared momentum at full resolution and compresses the slower residual.

\paragraph{How much adaptivity can a summary retain?}
Section~\ref{sec:adapt} characterizes the energy budgets recoverable from a linear summary and quantifies the variance penalty for an unobservable budget. For the clipped innovation itself, we derive an exact worst-case error and matching local minimax bounds over continuous encoders and measurable decoders.

\paragraph{How should the state determine the update?}
Section~\ref{sec:design} constructs normalized gains from groups of coordinates. For matrix summaries we characterize when \textbf{Marc} (\textbf{M}arginally \textbf{a}dditive \textbf{r}esidual \textbf{c}orrection) is locally optimal and derive an inverse-square alternative. We compare these rules both at a common history and along independent training trajectories.

\section{Related Work}

\paragraph{Memory-efficient optimizer state.}
Prior methods reduce AdamW's $2mn$ scalar state per $m\times n$ matrix in distinct ways: Adafactor factors the second moment into row and column means \citep{shazeer18a}, SM3 tracks scales over a coordinate cover \citep{sm3}, Adam-mini shares one scale per parameter block \citep{adamini}, Lion omits the second moment via sign updates \citep{lion}, and SCALE restricts momentum to the output layer \citep{glentis2026scale}. Table~\ref{tab:state} compares recurrent storage. We study how best to allocate a sublinear second-order budget when full momentum is retained.

\begin{table}[!ht]
\caption{Recurrent optimizer state for an $m\times n$ matrix, with $s=m+n$. Counts exclude gradient buffers and temporary scratch storage.}\label{tab:state}
\centering\small
\begin{tabular*}{\columnwidth}{@{\extracolsep{\fill}}llr@{}}\toprule
Method & Stored scale statistic & Scalars\\\midrule
AdamW & Entrywise mean square & $2mn$\\
Adafactor$^*$ & Factored mean square & $s$\\
Lion & None & $mn$\\
Adam-mini$^\dagger$ & Group mean square & $mn+k$\\
CAME & Two factored statistics & $mn+2s$\\
\textbf{Marc} & Factored squared residual & $mn+s$\\\bottomrule
\end{tabular*}
\par\smallskip\raggedright\footnotesize $^*$Adding first-order momentum requires $+mn$ entries. $^\dagger$For a block partitioned into $k$ shared-scale groups.
\end{table}

\paragraph{Prediction-error scaling and robust clipping.}
AdaBelief tracks dense squared deviations from momentum \citep{adabelief}, whereas CAME factors residuals after gradient normalization to estimate confidence \citep{came}. Marc instead accumulates prediction errors directly in gradient units so that weighted residual energies are recoverable from axis means, and applies coordinatewise innovation clipping akin to robust filtering \citep[Eq.~(3.1)]{ruckdeschel2010rls}.

\paragraph{Nonlinear state compression.}
Our minimax lower bound builds on continuous nonlinear approximation \citep{devore1989}, extended to an interactive setting where the decoder observes both a low-dimensional continuous code and a fresh stochastic gradient.

\section{Residual Decomposition and Two-Clock Compression}\label{sec:residual}

Consider an $m\times n$ parameter matrix with input $G_t$, where squares, divisions, and square roots act entrywise. Let $\row$, $\col$, and $\av$ denote row, column, and global means. For a block of $d=mn$ coordinates, we set $\bar X=\av X$, $\avgip{A}{X}=\av(AX)$, and $\anorm{X}^2=\av(X^2)$.

\subsection{Exact Decomposition of the Second Moment}
\begin{theorem}[Shared decay, \citealp{zhou2026hiddenratio}, Appendix Eq.~(17)]\label{thm:decomp}
Let $M_t=\beta M_{t-1}+(1-\beta)G_t$ and $V_t=\beta V_{t-1}+(1-\beta)G_t^2$ with $0<\beta<1$ and zero initialization. Then $V_t=M_t^2+N_t$, where $N_0=0$ and
\[
 N_t=\beta N_{t-1}+\beta(1-\beta)(G_t-M_{t-1})^2.
\]
\end{theorem}

The remainder $N_t$ accumulates squared momentum prediction errors \citep{west}. Since $M_t$ is stored densely, approximating $N_t$ introduces only the residual reconstruction error into $V_t$. For a constant gradient, factoring $N_t$ by row and column means reduces Frobenius error by $\beta^t$ relative to factoring $V_t$ directly, though a sign reversal can invert this ordering (Appendix~\ref{app:resid}).

\paragraph{Extension to unequal decay rates.}
When $M_t$ and $V_t$ use decay rates $0\le a<1$ and $0<b<1$, the largest uniform constant satisfying $V_t\ge c_*M_t^2$ across all horizons and histories is $c_*=(1-b)(b-a^2)_+/[b(1-a)^2]$. For $b>a^2$, the remainder $Q_t=V_t-c_*M_t^2$ obeys
\begin{equation}\label{eq:q}
 Q_t=bQ_{t-1}+\frac{1-b}{b}
 \left[aG_t-\frac{b-a^2}{1-a}M_{t-1}\right]^2 .
\end{equation}
This sharp bound follows from weighted Cauchy--Schwarz (Appendix~\ref{app:resid}). At $(a,b)=(0.9,0.999)$, we have $c_*\approx 0.01892$, leaving over $98\%$ of the limiting scale in $Q_t$ even for a constant nonzero gradient.

\subsection{Two-Clock Residual Scale Proxy}
To preserve full squared momentum while adapting scale more slowly than direction, we maintain $M_t$ with decay $\beta$ and define the latent residual energy
\begin{equation}\label{eq:latent}
 S_t=\rho S_{t-1}+(1-\rho)\beta(G_t-M_{t-1})^2
\end{equation}
from $S_0=0$. Applying any fixed linear map $L$ to~\eqref{eq:latent} updates $LS_t$ online without materializing $S_t$. At step $t\ge 2$, define
\[
 B=\frac{M_{t-1}}{1-\beta^{t-1}},\quad
 N=\frac{S_{t-1}}{1-\rho^{t-1}},\quad X=B^2+N+e,
\]
with stabilizer $e>0$. Unlike Adam's second moment, this two-clock proxy decouples the directional decay $\beta$ from the residual decay $\rho$.

\paragraph{Residual versus total-scale reconstruction.}
Given $B$, the summaries $LN$ and $LX$ determine one another. This permits a comparison of reconstruction rules at fixed information (Section~\ref{sec:exp-recon}). Marc tracks $R=\row N$ and $C=\col N$ via uncorrected averages $r_{t-1},c_{t-1}$, and forms
\begin{equation}\label{eq:history}
 \widetilde N_{ij}=\frac{R_i C_j}{\max(\bar R,\kappa)},
 \qquad P_{ij}=\frac{B_{ij}}{\sqrt{B_{ij}^2+\widetilde N_{ij}+e}},
\end{equation}
with $\kappa=10^{-30}$. When the guard is inactive,~\eqref{eq:history} recovers any positive rank-one residual exactly even if $B^2+N$ has full rank, whereas factoring $B^2+N$ directly discards coordinatewise structure already present in $B^2$.

\paragraph{Two-channel update structure.}
After observing $G_t$, bias-corrected momentum updates to $B+\omega_t(G_t-B)$ with $\omega_t=(1-\beta)/(1-\beta^t)$. We normalize the prediction and innovation separately. Given a squared gain $A=K^2\ge 0$ chosen before observing $G_t$, our update family sets
\begin{equation}\label{eq:update}
 U_t=P+Z_A,\quad
 Z_A=\clip_{[-\tau,\tau]}\big(\omega_t\sqrt A\,(G_t-B)\big),
\end{equation}
where $P$ depends only on history and clipping acts coordinatewise. Because the same stored means $(R,C)$ support many gains $A$, we next analyze which adaptive properties survive state compression.

\section{Limits of Preserving Adaptive Corrections}\label{sec:adapt}

A compressed summary may determine the total energy of an innovation step while obscuring how that energy should be allocated across coordinates. We analyze scalar budget identifiability first and vector-level correction error second.

\subsection{Identifiable Weighted Residual Budgets}
Fix $B$ and the linear summary $s=LN$. For a squared gain $A=A(B,s)$, let $H_N=\avgip{A}{N}$ denote the weighted residual energy. We call $H_N$ \emph{identifiable} if it is invariant over all $N\ge 0$ satisfying $LN=s$.

\begin{theorem}[Identifiable budgets]\label{thm:margins}
Suppose $LN=s$ admits a strictly positive solution $N>0$. Then $H_N$ is identifiable if and only if $A\in\operatorname{range}(L^\top)$. For row and column means, this holds if and only if $A_{ij}=x_i+y_j$, in which case
\begin{equation}\label{eq:budget}
 H_N=\tfrac1m\sum_i x_iR_i+\tfrac1n\sum_j y_j C_j .
\end{equation}
\end{theorem}

If $A=L^\top y$, then $H_N=y^\top s/d$ directly; conversely, small perturbations along $\ker L$ preserve both $LN=s$ and positivity, forcing $A\perp\ker L$ (Appendix~\ref{app:margins}). For example, two $2\times 2$ residuals equal to $2$ on the diagonal or off-diagonal share all row and column means equal to $1$, yet a diagonal indicator assigns budget $1$ to one and $0$ to the other, forcing error at least $1/2$ for any margin-based estimator. Additive gains remove this ambiguity.

\paragraph{Variance penalty of unobservable budgets.}
Fix a strictly positive center $N^0$ determined by $s$ and define the local feasible set $\mathcal N_\xi=\{N^0+v:Lv=0,\ |v|\le\xi N^0\}$ ($0<\xi\le 1$). The minimax absolute budget estimation error over $\mathcal N_\xi$ is
\begin{align}
 E_\xi(A)&=\inf_z\sup_{N\in\mathcal N_\xi}|z-\avgip{A}{N}|\nonumber\\
 &=\xi\min_y\avgip{N^0}{|A-L^\top y|}.
 \label{eq:dual}
\end{align}
The same quantity governs pre-clipping variance: if conditional gradient variances satisfy $\nu_i\le c_v N_i$ for some $N\in\mathcal N_\xi$ with $h=\avgip{A}{N^0}$, the worst-case average coordinate variance of the innovation is exactly
\begin{equation}\label{eq:var-price}
 \omega_t^2 c_v\big[h+E_\xi(A)\big].
\end{equation}
Thus identifiable nonnegative gains minimize worst-case variance at any fixed $h>0$ (Appendix~\ref{app:recovery}). However, identifiability alone does not ensure adaptivity: a constant gain $A\propto\one$ is identifiable whenever the global mean is observed, yet ignores coordinatewise scale differences.

\subsection{Exact Worst-Case Clipped Correction Error}
Comparing $Z_A$ with the dense-scale innovation $Z_*=Z_{1/X}$ on the same history and gradient isolates the gain via the \emph{adaptive update error}
\begin{equation}\label{eq:error}
 \mathcal E(A,X)=\E\anorm{Z_A-Z_*}^2,
\end{equation}
while the error of $P$ enters separately in the full step (Appendix~\ref{app:transfer}). Set $D=G_t-B$ and $\omega=\omega_t$. For fixed $X$, let $\mathcal P(X)$ contain all conditional laws satisfying $\E D_i^2\le c X_i$ coordinatewise ($c>0$), bounding both variance and squared prediction bias.

\begin{theorem}[Exact clipped error]\label{thm:clip-error}
Let $Y=AX$ and $b(y)=\min\{\omega^2c,\tau^2/\max(1,y)\}$. Then
\begin{equation}\label{eq:direct-risk}
 \sup_{\mathbb P\in\mathcal P(X)}\mathcal E(A,X)=
 \av\!\left[(\sqrt Y-1)^2 b(Y)\right].
\end{equation}
\end{theorem}

The discrepancy grows linearly in $|D_i|$ until the larger gain clips, and a two-point symmetric input attains the supremum (Appendix~\ref{app:updates}). Restricting $\mathcal P(X)$ to gradients satisfying a global norm constraint retains the upper bound but can exclude the extremizer.

\subsection{Minimax Error for a Fixed State Dimension}
Consider scales in a local ellipsoid around $t_0>\max_i(B_i^2+e)$,
\begin{equation}\label{eq:ellipsoid}
 X=t_0\one+\delta\Sigma^{1/2}v,\qquad \anorm v\le1,
\end{equation}
where $\Sigma\succeq 0$ has eigenvalues $\gamma_1\ge\cdots\ge\gamma_d\ge 0$ and $\delta>0$ keeps all residuals positive. We allow any continuous encoder $E:\mathcal X_\delta\to\R^r$ and any measurable decoder $H$ mapping $(E(X),D)$ to a prediction of $Z_*$.

\begin{theorem}[State dimension versus update error]\label{thm:update-limit}
Let $\risk_r$ be the minimax worst-case expected squared prediction error over all such encoders and decoders, scales in~\eqref{eq:ellipsoid}, and distributions in $\mathcal P(X)$. For $0\le r<d$ and $\tau>\omega\sqrt c$, as $\delta\downarrow 0$ with all other parameters fixed,
\begin{equation}\label{eq:state-limit}
 \risk_r=\frac{\omega^2c\,\delta^2}{4t_0^2}\gamma_{r+1}
       +O(\delta^3).
\end{equation}
Projecting $X-t_0\one$ onto the leading $r$ eigenvectors of $\Sigma$ attains this leading term.
\end{theorem}

\paragraph{Role of the first omitted direction.}
Inside a leading $(r+1)$-dimensional eigenspace, the Borsuk--Ulam theorem forces any continuous $r$-dimensional encoder to collide on antipodal perturbations. Presenting both with the same innovation input $D$ forces error on at least one. Conversely, storing the leading $r$ directions bounds the squared norm of the omitted scale component by $\delta^2\gamma_{r+1}$ (finite-radius bounds in Appendix~\ref{app:state-proof}). While an arbitrary dense eigenbasis is costly to maintain, we next show that structured group and axis averages suffice under natural matrix scale models.

\section{Normalized Gain Families and the Marc Update}\label{sec:design}

\subsection{Budget-Preserving Gain Families}
For any partition $\mathcal G$ of the parameter coordinates, let $x_i$ be the mean of $X$ in coordinate $i$'s group (computable from $B$ and group means of $N$). For exponent $p>0$, define
\begin{equation}\label{eq:partition}
 T_{\mathcal G,p}(X)_i=\frac{x_i^{-p}}{\av_j x_j^{1-p}} ,
\end{equation}
where the denominator averages over coordinates so larger groups receive proportional weight. Given $0\le\alpha\le 1$ and convex weights $w_\ell\ge 0$ ($\sum_{\ell=1}^k w_\ell=1$) over $k$ partitions $\{\mathcal G_\ell\}$, form
\begin{equation}\label{eq:family}
 A=\frac{\alpha}{\bar X}\one+
 (1-\alpha)\sum_{\ell=1}^k w_\ell T_{\mathcal G_\ell,p}(X).
\end{equation}
Since $\av(Xx^{-p})=\av(x^{1-p})$ within each group, every member satisfies
\begin{equation}\label{eq:unit}
 A>0,\qquad A\in\operatorname{range}(L^\top),
 \qquad \avgip{A}{X}=1
\end{equation}
at arbitrary positive scales. Appendix~\ref{app:general} extends this construction to overlapping averages from $LN$, and Table~\ref{tab:family} lists representative rules.

\paragraph{Group-energy justification for $p=1$.}
On a single partition where group $j$ has size fraction $\pi_j$, mean scale $x_j$, and squared gain $g_j\ge 0$, solving $\min_{g_j\ge 0}\max_j g_jx_j$ subject to $\sum_j\pi_j g_j x_j=1$ forces $g_j x_j=1$ for all $j$, uniquely selecting the reciprocal ($p=1$) without an extra normalizing reduction. Setting $k=1$, $p=1$, and $\alpha=1/2$ yields the blockwise rule used in our Marc--Adam-mini experiments.

\begin{table}[t]
\centering
\caption{Instances of the normalized gain family~\eqref{eq:family}. Counts include only residual statistics. The global mean is recovered from any full partition. The last three rows are evaluated in Table~\ref{tab:paired}.}
\label{tab:family}
\small
\begin{tabular*}{\columnwidth}{@{\extracolsep{\fill}}llcc@{}}
\toprule
Rule & Grouping & Stored & $(p,\alpha)$\\
\midrule
Global & One group & $1$ & $(1,1)$\\
Marc--Adam-mini & $k_b$ blocks & $k_b$ & $(1,1/2)$\\
\textbf{Marc} & Rows, columns & $m+n$ & $(1,1/2)$\\
Axes only & Rows, columns & $m+n$ & $(1,0)$\\
Inverse square & Rows, columns & $m+n$ & $(2,0)$\\
\bottomrule
\end{tabular*}
\end{table}

\paragraph{The Marc matrix rule.}
Choosing equally weighted row and column partitions ($w_1=w_2=1/2$) with $p=1$ and combining with~\eqref{eq:history} recovers Marc. Setting $a_i=\row_i(B^2+N)$, $b_j=\col_j(B^2+N)$, and $v_0=\av(B^2+N)$, Eq.~\eqref{eq:family} becomes
\begin{equation}\label{eq:gain}
 K_{ij}^2=\frac{\alpha}{v_0+e}+\frac{1-\alpha}{2}
 \left(\frac1{a_i+e}+\frac1{b_j+e}\right),
\end{equation}
with default $\alpha=1/2$, supplying a positive floor even on large-scale rows or columns. Throughout, \emph{Marc} denotes this reciprocal matrix rule.

\subsection{Local Minimax Attainability and Optimal Response}
Decompose an $m\times n$ matrix orthogonally into global mean, centered row/column effects, and residual interactions via orthogonal projections $P_0, P_A, P_I$, where $(P_A X)_{ij}=\row_i X+\col_j X-2\bar X$. Because row and column means share the grand mean, $P_0$ and $P_A$ span an observable subspace of dimension $r=m+n-1$. Under the structured covariance model
\begin{equation}\label{eq:axes}
 \Sigma=\gamma_0P_0+\gamma_AP_A+\gamma_IP_I,\quad
 \gamma_0\ge\gamma_A\ge\gamma_I>0 ,
\end{equation}
row and column means span a leading $r$-dimensional eigenspace for $m,n\ge 2$.

\begin{theorem}[Leading-order response of the matrix family]\label{thm:response}
Apply Eq.~\eqref{eq:family} with equally weighted row and column partitions under Theorem~\ref{thm:update-limit} and Eq.~\eqref{eq:axes}, with $s_p=(1-\alpha)p/2$. The worst-case error in~\eqref{eq:error} equals
\begin{equation}\label{eq:bestresponse}
 \frac{\omega^2c\delta^2}{4t_0^2}
 \max\{\gamma_I,(1-s_p)^2\gamma_A\}+O(\delta^3),
\end{equation}
attaining the minimax leading term if and only if $|1-s_p|\le\sqrt{\gamma_I/\gamma_A}$.
\end{theorem}

Here $\gamma_I$ reflects unobservable interactions, while $(1-s_p)^2\gamma_A$ reflects attenuation or over-amplification along observable axes. Default Marc ($s_p=1/4$) retains one quarter of the dense first-order axis response and attains the limit in~\eqref{eq:axes} whenever $\gamma_I/\gamma_A\ge 9/16$. Note that $\gamma_I/\gamma_A$ characterizes the uncertainty ellipsoid rather than a single batch's energy ratio.

\begin{figure}[t]
\centering
\includegraphics[width=.96\columnwidth]{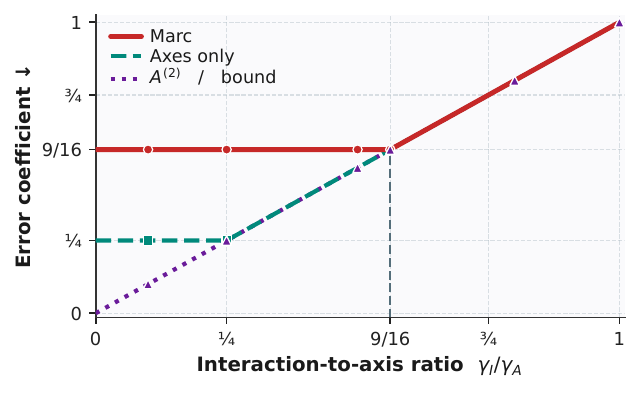}
\caption{Analytic leading-order coefficients from Eq.~\eqref{eq:bestresponse} (curves) and finite-difference checks on $4\times 5$ synthetic matrices (markers) with $\gamma_A=1$. All three coefficients coincide for $\gamma_I/\gamma_A\ge9/16$.}
\label{fig:response}
\end{figure}

\paragraph{Locally optimal inverse-square response.}
Setting $s_p=1$ removes the axis penalty for every admissible ratio. Choosing $p=2,\alpha=0$ with $u_i=a_i+e$ and $v_j=b_j+e$ yields
\begin{equation}\label{eq:square}
 A^{(2)}_{ij}=\frac12\left(
 \frac{u_i^{-2}}{\av_k u_k^{-1}}+
 \frac{v_j^{-2}}{\av_\ell v_\ell^{-1}}\right).
\end{equation}
This rule needs only two extra scalar reductions and no additional recurrent state, but its optimality is strictly local: a single small-scale row can cause its error to exceed Marc's (Appendix~\ref{app:family-proof}). To separate the exponent $p$ from global mixing $\alpha$, we also evaluate the axes-only reciprocal ($p=1,\alpha=0$, $s_p=1/2$).

\subsection{Variance Bounds, Direction Envelope, and Implementation}
\begin{corollary}[Historical energy budget]\label{cor:energy}
Let $H_B=\avgip{A}{B^2}$. Every gain in Eq.~\eqref{eq:family} satisfies $H_N+H_B=1-e\bar A\le 1$, so $\omega_t^2 H_N\le\omega_t^2(1-H_B)$.
\end{corollary}

\begin{assumption}[Fresh-sample variation]\label{as:variance}
Given $\F_{t-1}$, each coordinate of $G_t$ has finite conditional variance $\nu_{t,ij}$.
\end{assumption}
\begin{lemma}[Conditional innovation variance]\label{lem:var}
Under Assumption~\ref{as:variance}, $\Var(P_{ij}\mid\F_{t-1})=0$ and
\[
 \Var(U_{t,ij}\mid\F_{t-1})
 \le\min\{\omega_t^2 A_{ij}\nu_{t,ij},\tau^2\}.
\]
\end{lemma}
If $\row\nu_t\le c_v R$ and $\col\nu_t\le c_v C$ entrywise, the nonnegative additive form of~\eqref{eq:gain} yields
\begin{equation}\label{eq:cal}
 \av_{ij}\Var(U_{t,ij}\mid\F_{t-1})
 \le c_v\omega_t^2 H_N\le c_v\omega_t^2(1-H_B),
\end{equation}
though historical normalization alone does not enforce these future-variance bounds.

\begin{corollary}[Coordinatewise direction envelope]\label{cor:bound}
Before weight decay, $\norm{U_1}_\infty\le 1$ and $\norm{U_t}_\infty\le 1+\tau$ for $t\ge 2$.
\end{corollary}

\begin{figure*}[t]
\centering
\includegraphics[width=\textwidth]{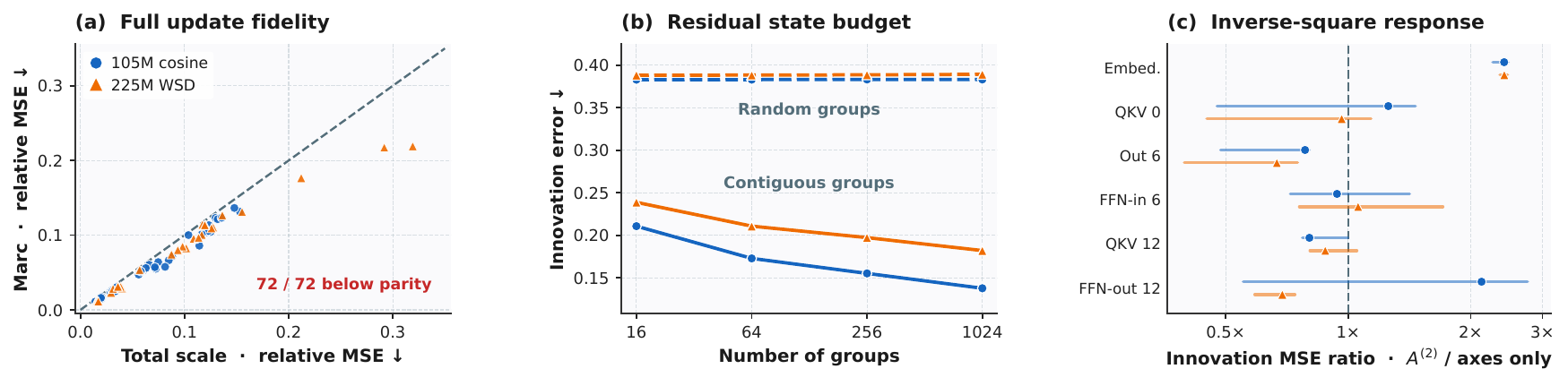}
\caption{Three comparisons at a common history. (a) Full-update error for residual and total-scale reconstruction at the same gain. Each point represents one matrix at one checkpoint. (b) Mean relative innovation error for contiguous and randomly permuted groups. (c) Ratios below one favor $A^{(2)}$ over the axes-only reciprocal. Markers and segments give the median and range over checkpoints for each matrix. Colors and symbols identify the two trajectories throughout.}
\label{fig:fixed}
\end{figure*}

\begin{algorithm}[t]
\caption{Marc for one matrix block}\label{alg:marc}
\small
\begin{algorithmic}[1]
\REQUIRE $W_0,\eta_t,\lambda$, decays $\beta,\rho$, mix $\alpha$, threshold $\tau$, floor $e$.
\STATE Set $M_0=0$, $r_0=0$, $c_0=0$.
\FOR{$t=1,\ldots,T$}
\STATE Receive $G_t$ and set $E_t=G_t-M_{t-1}$.
\IF{$t=1$}
\STATE $U_1=G_1/\sqrt{\max(G_1^2,\av G_1^2)+e}$.
\ELSE
\STATE $d_M\gets 1-\beta^{t-1}$,\quad $d_N\gets 1-\rho^{t-1}$
\STATE $B=M_{t-1}/d_M,\ R=r_{t-1}/d_N,\ C=c_{t-1}/d_N$
\STATE Set $\omega_t=(1-\beta)/(1-\beta^t)$.
\STATE Compute $P$ by \eqref{eq:history} and $K$ by \eqref{eq:gain}.
\STATE $U_t\gets P+\clip_{[-\tau,\tau]}(\omega_t K(G_t-B))$.
\ENDIF
\STATE $W_t=(1-\eta_t\lambda)W_{t-1}-\eta_t U_t$.
\STATE $M_t=\beta M_{t-1}+(1-\beta)G_t$.
\STATE $r_t=\rho r_{t-1}+(1-\rho)\beta\,\row(E_t^2)$.
\STATE $c_t=\rho c_{t-1}+(1-\rho)\beta\,\col(E_t^2)$.
\ENDFOR
\end{algorithmic}
\end{algorithm}

Algorithm~\ref{alg:marc} uses defaults $\beta=0.9$, $\rho=0.999$, $\alpha=0.5$, $\tau=2$, and $e=10^{-16}$. Each FP32 matrix requires $4(mn+m+n)$ recurrent bytes versus $8mn$ for AdamW, while 1D vectors keep dense residuals. A single-pass Triton kernel updates weights and momentum while accumulating the row and column sums for the next step (Appendix~\ref{app:impl}).

\paragraph{Minimal continuous state dimension.}
Because row and column means share one scalar, exact reproduction of the clipped Marc direction for all real histories ($0<\beta,\rho<1$, $0\le\alpha<1$) requires at least $mn+m+n-1$ continuously encoded real variables (Appendix~\ref{app:exact-state}). Our implementation keeps one redundant scalar for symmetric reductions. This exact-reproduction count is distinct from Theorem~\ref{thm:update-limit}, which allows arbitrary encoders and nonzero error.

\section{Convergence Analysis}\label{sec:conv}

For the reciprocal Marc update, let $h_t=\nabla F(w_{t-1})$, and let $d$ denote the total number of model parameters across all blocks.

\begin{assumption}[Objective smoothness and gradient oracle]\label{as:descent}
The objective $F$ is $L$-smooth and bounded below by $F_*$. The optimizer inputs satisfy $\|G_t\|_\infty\le g_*$ almost surely and $\E\|G_t-h_t\|_2^2\le\delta_g^2$, with constant step size $\eta>0$ and weight decay $\lambda=0$.
\end{assumption}

\begin{proposition}[Non-asymptotic stationarity]\label{prop:station}
Under Assumption~\ref{as:descent}, let $D=\sqrt d(1+\tau)$, let $q$ be the maximum of $1$ and the smaller dimension $\min(m,n)$ across all matrix blocks, and define $\gamma=[e+g_*^2(1+4\beta q)]^{-1/2}$, $s=[2L\eta D/(1-\beta)+3\delta_g]/\sqrt e$, and $\Delta_1=\E F(w_1)-F_*$. Then for all $T\ge 2$,
\begin{equation}\label{eq:rate}
 \frac{\sum_{t=2}^T\E\|h_t\|_2^2}{T-1}
 \le\frac{2\Delta_1}{\gamma\eta(T-1)}
 +\frac{L\eta D^2}{\gamma}+\frac{s^2}{\gamma^2}.
\end{equation}
\end{proposition}

Setting $\eta\asymp T^{-1/2}$ with diminishing oracle error $\delta_g^2=O(T^{-1/2})$ yields an $O(T^{-1/2})$ average squared gradient norm, whereas a fixed absolute noise level leaves an additive error floor. Appendix~\ref{app:descent} gives the proof and extensions to weight decay and relative noise.

\section{Experiments}\label{sec:experiments}
We evaluate Sections~\ref{sec:residual}--\ref{sec:design} at fixed histories and along training trajectories. Paired runs share initialization, data order and the PyTorch implementation. We benchmark fused kernels separately.

\subsection{Does residual compression preserve the update?}\label{sec:exp-recon}
We track six matrices at seven checkpoints of 105M GPT with cosine decay and five of 225M GPT with warmup--stable--decay (WSD). At each checkpoint, we freeze the model and state and evaluate 64 batches. We divide the mean squared error (MSE) by the dense target's mean squared norm before averaging over matrices and checkpoints (Appendix~\ref{app:fixed}).

At fixed gain, fitting the residual in Eq.~\eqref{eq:history} instead of $B^2+N$ reduces scale error in 71 of 72 cases and full-update error in all 72 (Figure~\ref{fig:fixed}a). Mean relative full-update MSE falls from $0.0822$ to $0.0696$ ($15.3\%$). Direct scale fitting raises validation negative log-likelihood (NLL) by $0.01016$ in paired 225M training (Table~\ref{tab:paired}a).

\begin{figure*}[t]
\centering
\includegraphics[width=\textwidth]{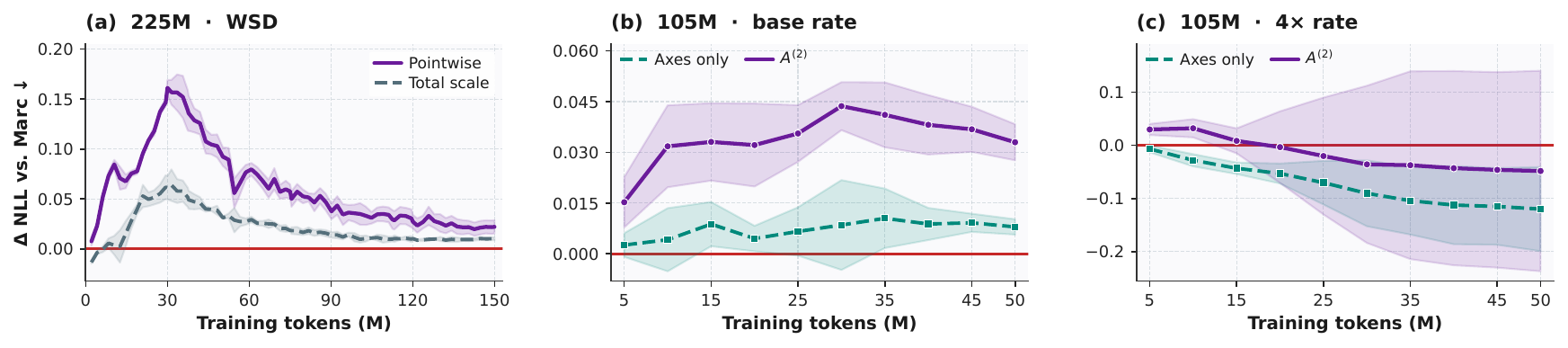}
\caption{Validation NLL of each variant minus Marc at the same step. Positive differences favor Marc. Lines show means and shading shows one sample standard deviation of the three within-seed differences. The red line marks parity. The 105M panels use different vertical scales.}
\label{fig:paired}
\end{figure*}

\begin{table*}[t]
\caption{Paired validation NLL at fixed state size. Each column reports three seeds. Left, differences from the PyTorch Marc reference, computed within seed before averaging. Right, mean NLL at two shared peak rates and the local response from Theorem~\ref{thm:response}.}
\label{tab:paired}
\centering\small
\begin{minipage}[t]{.505\textwidth}
\centering\textbf{(a) 225M GPT, 150M tokens, WSD}\\[3pt]
\begin{tabular*}{\linewidth}{@{\extracolsep{\fill}}lrr@{}}
\toprule
Rule & NLL $\pm$ SD & $\Delta$ vs.\ Marc $\pm$ SD\\
\midrule
Marc & $\mathbf{3.60974}\pm.00337$ & $0$\\
Total scale & $3.61990\pm.00251$ & $+.01016\pm.00145$\\
Pointwise & $3.63187\pm.00557$ & $+.02212\pm.00661$\\
\bottomrule
\end{tabular*}
\end{minipage}
\hfill
\begin{minipage}[t]{.455\textwidth}
\centering\textbf{(b) 105M GPT, 50M tokens, cosine}\\[3pt]
\begin{tabular*}{\linewidth}{@{\extracolsep{\fill}}lcrr@{}}
\toprule
Rule & $s_p$ & $1\times$ & $4\times$\\
\midrule
Marc & $1/4$ & \textbf{4.41241} & 5.07038\\
Axes only & $1/2$ & 4.42037 & \textbf{4.95039}\\
$A^{(2)}$ & $1$ & 4.44540 & 5.02194\\
\bottomrule
\end{tabular*}
\end{minipage}
\end{table*}

\begin{table*}[t]
\caption{Three paired seeds per task, mean $\pm$ sample SD. Left, 225M GPT on 150M tokens under warmup, stable learning rate and decay (WSD). Right, ViT-S/16 on Tiny-ImageNet-200 for 150 epochs. State includes persistent caches, in bytes per parameter.}
\label{tab:225m-vit}
\centering
\scriptsize
\begin{minipage}[t]{0.50\textwidth}
\centering
\textbf{(a) 225M GPT + WSD Schedule (3 Seeds)}\\[3pt]
\setlength{\tabcolsep}{3.8pt}
\begin{tabular}{lrrr}
\toprule
Method & Val PPL$\downarrow$ & State (B/p) & Peak (GiB)\\
\midrule
Lion & \textbf{36.92 $\pm$ 0.02} & 4.000 & 6.20\\
Marc (fused) & 37.09 $\pm$ 0.11 & 4.017 & 6.20\\
AdamW & 37.91 $\pm$ 0.28 & 8.000 & 7.06\\
Adafactor & 38.31 $\pm$ 0.29 & 0.006 & 5.34\\
AdamW 8-bit & 38.40 $\pm$ 0.28 & 2.033 & 5.79\\
Adam-mini & 41.40 $\pm$ 2.71 & 4.003 & 6.20\\
\bottomrule
\end{tabular}
\end{minipage}
\hfill
\begin{minipage}[t]{0.48\textwidth}
\centering
\textbf{(b) ViT-S/16 Tiny-ImageNet-200 (3 Seeds)}\\[3pt]
\setlength{\tabcolsep}{3.5pt}
\begin{tabular}{lrrr}
\toprule
Method & Best Top-1$\uparrow$ & Final Top-5$\uparrow$ & State\\
\midrule
Muon & \textbf{61.96 $\pm$ 0.12\%} & \textbf{81.51 $\pm$ 0.14\%} & 4.09\\
Marc-aligned & 52.83 $\pm$ 0.84\% & 76.72 $\pm$ 0.82\% & 4.05\\
AdamW & 47.96 $\pm$ 0.85\% & 72.94 $\pm$ 0.76\% & 8.00\\
Lion & 47.86 $\pm$ 7.21\% & 69.75 $\pm$ 10.63\% & 4.00\\
\bottomrule
\end{tabular}
\end{minipage}
\end{table*}

\subsection{How much adaptivity survives compression?}\label{sec:exp-budget}
\paragraph{Energy recovery.}
Replacing $N$ by $\widetilde N$ at fixed Marc gain changes $\avgip{A}{N}$ by at most $7.43\times10^{-7}$ in relative terms, consistent with Theorem~\ref{thm:margins}. For the pointwise rule $A=1/(B^2+\widetilde N+e)$, the budget $\avgip{A}{X}$ evaluated on the dense scale ranges from $0.984$ to $1.500$.

\paragraph{State dimension and structure.}
Increasing group count from 16 to 1,024 reduces relative innovation MSE from $0.222$ to $0.156$ for contiguous groups. Random groups remain near $0.385$ (Figure~\ref{fig:fixed}b). At dimension $m+n-1$, preserving the original axes reduces Marc's error by $39.7\%$ relative to shuffled axes. This tests summary structure. The traces do not identify the spectrum in Theorem~\ref{thm:update-limit}.

\subsection{Which gain should the state induce?}\label{sec:choice}
\paragraph{Local response and observed gradients.}
At $\alpha=0$, $A^{(2)}$ approximates the dense gain more closely than the reciprocal along all 72 observed directions near a common scale (Theorem~\ref{thm:response}), but in only 30 cases at the original scale. With probe gradients and clipping, $A^{(2)}$ reduces innovation MSE in 41 cases, including all 12 attention output observations and none of the 12 embedding observations (Figure~\ref{fig:fixed}c).

\paragraph{Three-seed gain comparison.}
We train 105M GPT for 50M tokens at peak rates $3\times10^{-4}$ and $1.2\times10^{-3}$ (Figure~\ref{fig:paired}). Marc wins on all seeds at the base rate. Removing global mixing costs $0.00796\pm0.00228$ NLL. Raising $p$ from one to two at $\alpha=0$ adds $0.02503\pm0.00587$ (paired mean $\pm$ SD). At $4\times$, axes only wins on every seed. All nine method--seed pairs favor the base rate, motivating our choice of Marc. We did not tune these gains individually.

\paragraph{Fidelity and training loss.}
Pointwise is closer to the dense innovation in all 72 cases, yet raises 225M WSD NLL by $0.02212$. At 105M it trails Marc early but leads after 300M tokens under both schedules (Appendix~\ref{app:schedules}). Equation~\eqref{eq:error} compares individual corrections at a common history.

\begin{table}[!t]
\centering
\caption{Block summaries at 105M and 50M tokens. Validation perplexity at $4.004$ B/parameter, seed 7.}
\label{tab:blocks}
\small
\begin{tabular*}{\linewidth}{@{\extracolsep{\fill}}lrrr@{}}
\toprule
Rule & $1\times$ & $2\times$ & $4\times$\\
\midrule
Adam-mini & 95.95 & 142.49 & 524.48\\
Block residual alone & 107.05 & -- & 511.54\\
Marc--Adam-mini & \textbf{85.41} & \textbf{100.00} & \textbf{161.75}\\
\bottomrule
\end{tabular*}
\end{table}

\paragraph{Block summaries.}\label{sec:exp-blocks}
At 105M, applying Eq.~\eqref{eq:family} to Adam-mini blocks lowers base-rate perplexity from $95.95$ to $85.41$. The residual alone gives $107.05$ (Table~\ref{tab:blocks}).

\begin{figure*}[t]
\centering
\includegraphics[width=.91\textwidth]{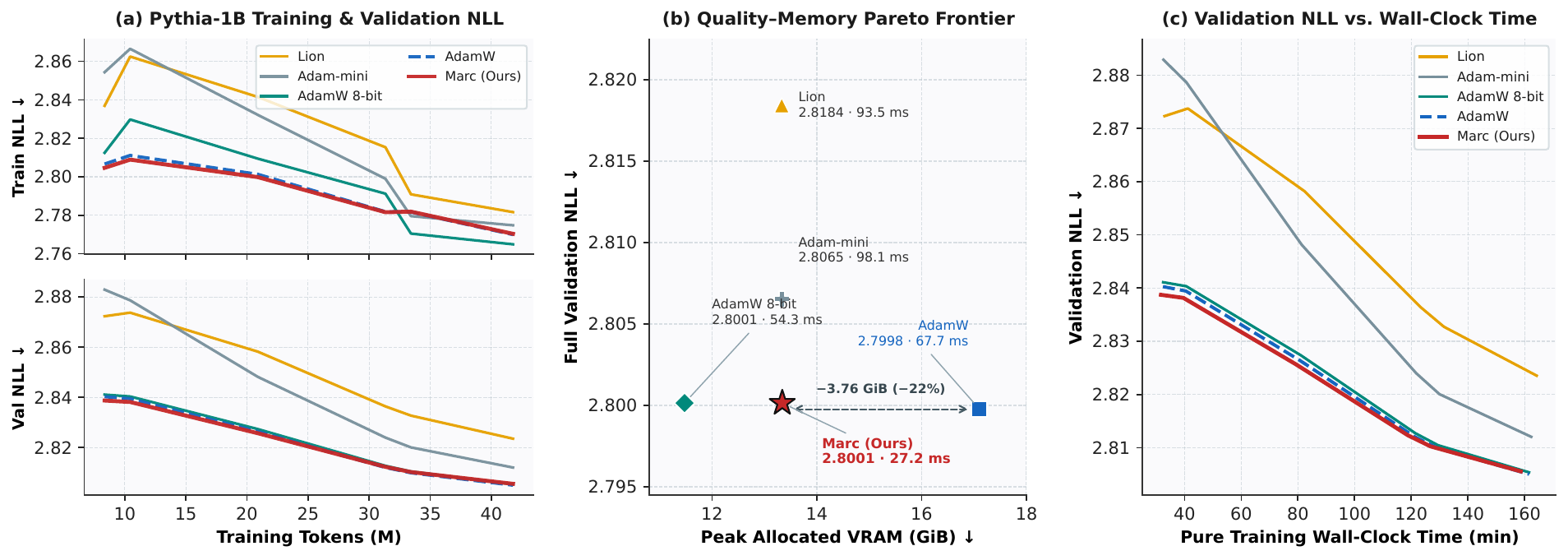}

\caption{Pythia-1B continued pretraining over 41.77M tokens, two-seed means. The three panels show losses by token count, validation NLL versus peak allocation with optimizer latency, and validation NLL by training time. Marc saves $3.76$ GiB relative to AdamW.}
\label{fig:pythia1b}
\end{figure*}

\begin{figure*}[t]
\centering
\includegraphics[width=.91\textwidth]{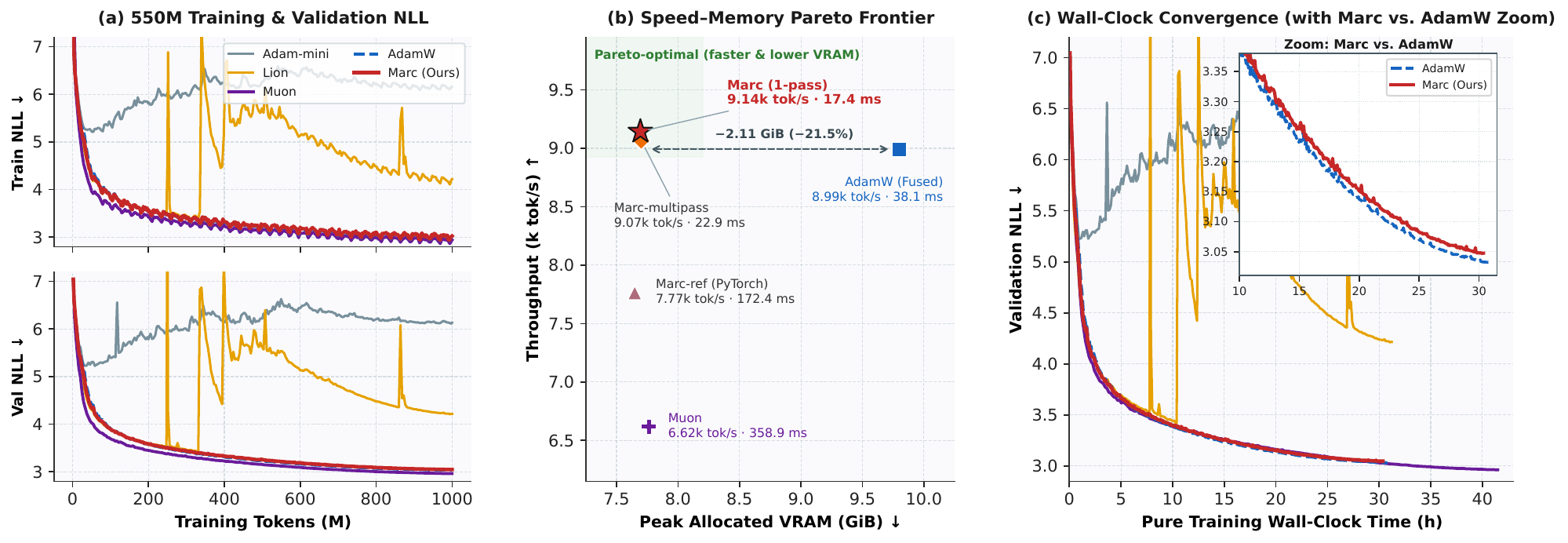}

\caption{550M GPT trained from scratch for 1B tokens. Training and validation trajectories flank the isolated throughput benchmark. Single-pass Marc processes $9{,}143$ tokens/s and saves $2.11$ GiB relative to fused AdamW in the isolated measurement.}
\label{fig:550m}
\end{figure*}

\begin{table*}[t]
\caption{550M GPT at 1B tokens, one seed per method. State is in bytes per parameter. The final column averages the eight zero-shot accuracies (\%).}
\label{tab:550m-downstream}
\centering
\scriptsize
\setlength{\tabcolsep}{3.8pt}
\begin{tabular*}{\textwidth}{@{\extracolsep{\fill}}lrrrrrrrrrrrr@{}}
\toprule
Method & State & Val PPL$\downarrow$ & Test PPL$\downarrow$ & SciQ & BoolQ & PIQA & WinoG. & OBQA & HellaS. & ARC-C & CSQA & \textbf{Avg-8}$\uparrow$\\
\midrule
\textbf{Marc (Ours)} & 4.01 & 21.06 & 20.42 & \textbf{64.10} & \textbf{62.14} & \textbf{61.92} & 52.17 & \textbf{31.80} & 30.79 & 24.40 & 19.66 & \textbf{43.37}\\
AdamW & 8.00 & 20.74 & 20.11 & 63.90 & 61.35 & 60.99 & \textbf{52.57} & 30.60 & 31.45 & 25.43 & \textbf{19.82} & 43.26\\
Muon & 4.16 & \textbf{19.36} & \textbf{18.78} & 61.90 & 56.02 & 61.37 & 51.70 & 30.60 & \textbf{31.87} & \textbf{26.19} & 19.41 & 42.38\\
Lion & 4.00 & 67.72 & 66.50 & 42.90 & 59.33 & 52.83 & 50.04 & 24.20 & 26.48 & 22.87 & 19.66 & 37.29\\
Adam-mini & 4.00 & 460.61 & 466.34 & 24.10 & 37.80 & 50.76 & 49.17 & 24.00 & 25.85 & 23.72 & 19.33 & 31.84\\
\bottomrule
\end{tabular*}
\end{table*}

\subsection{Training Quality and Memory}\label{sec:exp-bench}
For 225M and Pythia-1B, we select learning rates in two stages on a separate run (Appendix~\ref{app:rates}). State counts include persistent caches. We report full training peaks separately from isolated kernel measurements.

\paragraph{Pythia-1B.} After 41.77M FineWeb-Edu tokens \citep{penedo2024fineweb} on Pythia-1B \citep{biderman2023pythia}, Marc uses $4.009$ versus $8.000$ bytes per parameter for AdamW. Peak allocation falls from $17.10$ to $13.34$~GiB. Over two seeds, validation perplexity is $16.447$ versus $16.441$ and test perplexity is $15.974$ versus $15.968$. Mean six-task zero-shot accuracy is $58.76\%$ versus $58.78\%$ (Figure~\ref{fig:pythia1b}, Tables~\ref{tab:cpt-seeds}--\ref{tab:pythia-downstream}).

\paragraph{550M pretraining.} After 1B tokens (Figure~\ref{fig:550m}), Marc reduces peak allocation from $10.70$ to $8.59$~GiB. Muon achieves the lowest validation perplexity ($19.36$), followed by AdamW ($20.74$) and Marc ($21.06$). Marc leads on SciQ, BoolQ, PIQA and OpenBookQA. Its eight-task mean is $43.37\%$, compared with $43.26\%$ for AdamW and $42.38\%$ for Muon (one seed, Table~\ref{tab:550m-downstream}).

\paragraph{Language and vision.} At 225M, fused Marc improves on AdamW in validation perplexity ($37.09$ versus $37.91$) and peak memory ($6.20$ versus $7.06$~GiB). Lion achieves the lowest perplexity ($36.92$). On Tiny-ImageNet, decay-aligned Marc exceeds AdamW by $4.87$ points in best top-1 accuracy and trails Muon (Table~\ref{tab:225m-vit}). On CIFAR-100, direct scale fitting lowers reference accuracy from $64.15\%$ to $58.68\%$ (Figure~\ref{fig:vit-ablation}).

\paragraph{Throughput.} The single-pass kernel reduces optimizer latency from $38.06$ to $17.45$~ms at 550M ($2.18\times$) and from $67.83$ to $27.16$~ms at 1B ($2.49\times$) relative to fused AdamW. These savings apply to the optimizer step alone. At 550M, the full step takes $896.0$ versus $911.1$~ms. End-to-end throughput increases by $1.7\%$ at 550M and $2.6\%$ at 1B. At 105M, fused AdamW has lower optimizer latency ($7.70$ versus $10.38$~ms, Table~\ref{tab:speed-all}).

\section{Conclusion}\label{sec:conclusion}
The state determines which energy budgets are identifiable. Its geometry limits the accuracy of the next correction. Marc stores $mn+m+n$ scalars and reduces full-update error relative to direct scale fitting on both trajectories. The inverse-square rule attains the local minimax bound within the axis model, yet the reciprocal mixture yields lower validation loss at the base rate. Relating single-step approximation to the evolution of the state remains open.
\clearpage
\bibliographystyle{icml2025}
\bibliography{references}
\clearpage\onecolumn\appendix
\section{Online Decomposition and the Choice of Compression Target}
\label{app:resid}
We use ordinary Euclidean norms after vectorizing a tensor, and take matrix squares in moment recurrences entrywise. For a matrix $X$, let $\av X=(mn)^{-1}\sum_{ij}X_{ij}$, and denote by $\row X$ and $\col X$ its vectors of row and column means. Throughout the proofs, the stabilizer $e>0$ lies \emph{inside} each squared scale, and claims about stored statistics hold in exact arithmetic.

\subsection{Proof of Theorem~\ref{thm:decomp} (Common-decay decomposition)}
\begin{proof}
For any scalars $x,y$ and $\beta\in(0,1)$, the difference between a weighted average of squares and the square of the weighted average is
\[
\beta x^2+(1-\beta)y^2-[\beta x+(1-\beta)y]^2=\beta(1-\beta)(y-x)^2.
\]
Setting $x=M_{t-1}$ and $y=G_t$, and adding $\beta(V_{t-1}-M_{t-1}^2)$ to both sides, gives
$V_t-M_t^2=\beta(V_{t-1}-M_{t-1}^2)+\beta(1-\beta)(G_t-M_{t-1})^2$.
Since $M_0=V_0=N_0=0$, induction on $t$ yields $V_t=M_t^2+N_t$.
\end{proof}

\subsection{Sharp coefficient for unequal decays}
For $0\le a<1$, $0<b<1$, define the finite-horizon coefficient
$c_t=(1-b)/[(1-a)^2\sum_{k=0}^{t-1}(a^2/b)^k]$. We show that $c_t$ is the sharp bound at time $t$ and $c_*=\inf_t c_t$.

\begin{proof}
Fix a coordinate and a horizon $t$. With $u_k=G_{t-k}$, $p_k=(1-a)a^k$ and $w_k=(1-b)b^k$, the zero initial conditions give $M_t=\sum_k p_ku_k$ and $V_t=\sum_k w_ku_k^2$, where $0\le k<t$. Weighted Cauchy--Schwarz yields
\[
 M_t^2=\left(\sum_k(p_k/\sqrt{w_k})(\sqrt{w_k}u_k)\right)^2
 \le V_t\sum_k p_k^2/w_k=V_t/c_t .
\]
Choose $u_k=s(a/b)^k$ with $s\ne0$, interpreting zeroth powers as one. The two factors in Cauchy--Schwarz are proportional as vectors in $k$ and $M_t\ne0$. Hence $c_t$ is attained. Summing the geometric series gives the stated infimum when $a^2/b<1$. At equality the sum is $t$, and above one it grows exponentially, so in both regimes the uniform coefficient is zero. For any $c>c_*$ choose a finite $t$ with $c_t<c$ and use its equality path. This proves sharpness even when the infimum is only approached.

To obtain an independent online residual, put $m=M_{t-1},g=G_t$ and subtract $b(V_{t-1}-cm^2)$ from $V_t-cM_t^2$. The resulting quadratic $Am^2+Bmg+Cg^2$ has
\[
 A=c(b-a^2),\quad B=-2ca(1-a),\quad C=1-b-c(1-a)^2 .
\]
Its determinant is $AC-B^2/4=c[(b-a^2)(1-b)-cb(1-a)^2]$. For $b>a^2$ the unique nonzero root is $c_*$. Substitution gives precisely the nonnegative square in \eqref{eq:q}. Induction from zero gives the identity, and subtraction gives the error transfer. If $b=0$ and $a>0$, the path $(1,0)$ forces a zero all-horizon coefficient. If both are zero, $V_t=M_t^2$ and the sharp coefficient is one.
\end{proof}
In the following matched-decay calculation we set $a=b=\beta$, so $Q_t=N_t$. The historical distribution then has remaining mass $\beta^t$ on the zero initial observation.

\paragraph{Two clocks and bias correction.}
Let $z=1-\beta^t>0$, $\widehat V=V_t/z$ and $\widehat M=M_t/z$. Even with $\rho=\beta$, normalization yields
\begin{equation}
\widehat V-\widehat M^2=N_t/z-(1-z)\widehat M^2 .
\end{equation}
Thus $\widehat M^2+N_t/z$ differs from $\widehat V$ by $\beta^t\widehat M^2$. When $\rho\ne\beta$, the latent stored energy has weights $\beta(1-\rho)\rho^{t-s}$ on $(G_s-M_{s-1})^2$ instead of $\beta(1-\beta)\beta^{t-s}$. No common bias-correction scalar equates these sequences of weights in general. The implementation deliberately uses the faster average for direction and a longer energy history for scale.

\subsection{Two Equal-Budget Comparisons}
For $X\ge0$, use $\recon(X)_{ij}=(\row_iX)(\col_jX)/\av X$ if $\av X>0$, and $\recon(0)=0$. Set $\EE(X)=\|\recon(X)-X\|_F$. This diagnostic reconstruction has no denominator floor. Homogeneity $\recon(cX)=c\recon(X)$ for $c\ge0$ implies $\EE(cX)=c\EE(X)$.

\paragraph{Persistent signal.}
Fix $G_s=G$ for $1\le s\le t$ and set $z=1-\beta^t$. Then $M_t=zG$, $V_t=zG^2$ and $Q_t=z(1-z)G^2$. The direct error is $z\EE(G^2)$ and the residual error is $z(1-z)\EE(G^2)$. Their ratio, when defined, is exactly $\beta^t$. For example $G=\left(\begin{smallmatrix}2&1\\1&2\end{smallmatrix}\right)$ has constant row and column mean square $5/2$, while its actual squared entries are $4$ and $1$. The improvement grows as momentum learns the pattern. When $\EE(G^2)=0$, both reconstructions are exact.

\paragraph{Sign reversals.}
Take $G_1=\boldsymbol{1}$ and $G_2=\left(\begin{smallmatrix}1&-1\\-1&1\end{smallmatrix}\right)$. Then $V_2=(1-\beta^2)\boldsymbol{1}$ and $\EE(V_2)=0$. On the diagonal, $M_2=(1-\beta)(\beta+1)$; off the diagonal it is $(1-\beta)(\beta-1)$. The squared diagonal and off-diagonal entries differ by $4\beta(1-\beta)^2>0$ for $0<\beta<1$. Hence $Q_2=V_2-M_2^2$ has two distinct values and equal row and column averages. Its product table is constant, giving $\EE(Q_2)>0$. The examples compare reconstruction on the same trace. Independent training runs need not visit the same points.

\section{Proofs for Budget Identifiability and Normalization}
\label{app:margins}
\subsection{Proof of Theorem~\ref{thm:margins}}
\begin{proof}
Set $\ip{A}{N}_{\av}=(mn)^{-1}\sum_{ij}A_{ij}N_{ij}$. If $A_{ij}=x_i+y_j$, sum the $x_i$ terms along rows and the $y_j$ terms along columns. The result is $m^{-1}\sum_i x_iR_i+n^{-1}\sum_j y_j C_j$, which only uses the observed quantities.

Conversely, fix distinct rows $i,k$ and columns $j,\ell$. Let $D$ have entries $+1$ at $(i,j),(k,\ell)$, entries $-1$ at $(i,\ell),(k,j)$, and zeros elsewhere. The all-ones table and $\boldsymbol{1}+uD$ have identical margins and are nonnegative for $|u|\le1$. Identifiability therefore implies
\begin{equation}
0=mn\ip{A}{D}_{\av}=A_{ij}-A_{i\ell}-A_{kj}+A_{k\ell}.
\label{eq:rectangle}
\end{equation}
Taking $k=\ell=1$ as reference indices gives $A_{ij}=A_{i1}+A_{1j}-A_{11}$. Choose $x_i=A_{i1}$ and $y_j=A_{1j}-A_{11}$; the reference row and column satisfy this identity directly. If $m=1$ or $n=1$, every weight already has an additive representation. The ambiguity $x_i\mapsto x_i+c$, $y_j\mapsto y_j-c$ leaves both $A$ and the computed budget unchanged.
\end{proof}

\paragraph{Gains that depend on the observed margins.}
Fix compatible positive $R,C$. The product table $N^0_{ij}=R_iC_j/\bar R$ is strictly positive and has those margins. Every rectangle admits a sufficiently small perturbation $N^0\pm uD$ inside that set. A gain selected from $B,R,C$ stays fixed as $N$ varies, so the proof applies to each such fixed set. When $R_i=0$ or $C_j=0$, nonnegativity forces the corresponding entries of every feasible table to vanish. Only the submatrix on positive rows and columns is constrained by the converse. For the all-zero table every budget is zero. This explains the universal quantifier in Theorem~\ref{thm:margins}.

\paragraph{An indistinguishability bound.}
On a compatible pair $N^\pm=N^0\pm uD$, any estimator that sees only the margins must give the same prediction. Its maximum absolute error over the pair is at least $|u|\,|A_{ij}-A_{i\ell}-A_{kj}+A_{k\ell}|/(mn)$, half the distance between the two true budgets. For instance take $m=n=2$, $N^0=\boldsymbol{1}$, $u=1$, and $A$ equal to one on the diagonal and zero off it. The two budgets are $1$ and $0$. The bound $1/2$ is attained by predicting their midpoint. This failure is present with infinite numerical precision.

\subsection{Proof of Corollary~\ref{cor:energy} and the Denominator Guard}
\begin{proof}
For the reciprocal rule set $X_0=B^2+N$. Its row means, column means and global mean are $a_i,b_j,v_0$, respectively. Split the squared gain into its global, row and column terms. Direct summation gives
\[
\ip{K^2}{X_0}_{\av}
=\alpha\frac{v_0}{v_0+e}+
 \frac{1-\alpha}{2}\left(\frac{1}{m}\sum_i\frac{a_i}{a_i+e}
 +\frac{1}{n}\sum_j\frac{b_j}{b_j+e}\right).
\]
Each ratio belongs to $[0,1]$ and the three shares sum to one. Linearity splits the left side into $H_B+H_N$ with both terms nonnegative. This proves the claim. It also shows how to evaluate $H_N$ directly, by replacing the three numerators on the right by $\bar R,R_i,C_j$.
\end{proof}
For $\bar R>0$, the guarded table equals $\recon(N)\bar R/\max(\bar R,\kappa)$. Thus it preserves all margins when $\bar R\ge\kappa$. For $0<\bar R<\kappa$ the budget computed on that table is reduced by the same factor. The direct calculation with $R,C$ above stays exact. Under $B\mapsto cB$, $N\mapsto c^2N$, each gain denominator scales by $c^2$ if the stabilizer scales with it. With fixed $e,\kappa$, scale invariance is approximate away from both floors.

\section{Recovery error and correction error}\label{app:recovery}

\subsection{A sharp scalar recovery formula}
For general $L$, the proof of Theorem~\ref{thm:margins} applies whenever the fiber contains a strictly positive point. In the absence of such a point restrict both $A$ and $L$ to the union of the supports of the feasible residuals. Averaging one feasible witness per active coordinate gives a point positive on this restricted support. Retain the original divisor $d$ in all averages.

For Eq.~\eqref{eq:dual}, the alternatives are symmetric around $N^0$. Hence the best estimate is $h=\avgip{A}{N^0}$ and its error is the half-width of the interval of possible budgets. Introducing a multiplier $y$ for $Lv=0$ gives
\[
 E_\xi(A)
 =\max_{Lv=0,\ |v|\le\xi N^0}\frac{A^\top v}{d}
 =\min_y\max_{|v|\le\xi N^0}\frac{(A-L^\top y)^\top v}{d}
 =\xi\min_y\avgip{N^0}{|A-L^\top y|}.
\]
The middle equality follows from strong duality for a feasible bounded linear program. For the variance comparison, the average coordinate variance before clipping is $\omega_t^2\avgip{A}{\nu}$. For each allowed residual choose $G_t=B+\zeta\sqrt{c_v N}$ with independent symmetric signs $\zeta$. This reaches the coordinate bounds simultaneously. Maximizing over $N$ gives Eq.~\eqref{eq:var-price}. A gain outside the row space pays a strictly positive penalty since $N^0>0$ and the row space is closed. The symmetry is important. On a larger nonsymmetric fiber the same expression gives a lower bound on the excess above the center budget.

\subsection{Proof of Theorem~\ref{thm:clip-error}}\label{app:updates}
Fix the history and choose $A$ before observing $D$. In one coordinate put $p_1=\omega\sqrt{A_i}$ and $p_2=\omega/\sqrt{X_i}$. For a scalar input $z$, the squared difference of the two clipped outputs is at most
\[
 (p_1-p_2)^2\min\{z^2,\tau^2/\max(p_1,p_2)^2\}.
\]
Up to the first clipping threshold the bound is exact. Beyond it the absolute difference decreases to zero or, if one gain is zero, stays constant. Taking expectations and using $\E D_i^2\le cX_i$ proves the upper bound. Take the two signs of $\min\{\sqrt{cX_i},\tau/\max(p_1,p_2)\}$ with equal probabilities in each coordinate. This distribution attains all the scalar bounds and proves the formula. This argument optimizes the discrepancy between two coupled outputs, a different quantity from the variance of either one.

\subsection{Proof of Theorem~\ref{thm:update-limit}}\label{app:state-proof}
Let $\mathcal X_\delta$ be the scales in Eq.~\eqref{eq:ellipsoid}. In full, the criterion is
\[
 \risk_r=\inf_{E,H}\sup_{X\in\mathcal X_\delta}
 \sup_{\mathbb P\in\mathcal P(X)}
 \E_{\mathbb P}\anorm{H(E(X),D)-\clip_{[-\tau,\tau]}(\omega D/\sqrt X)}^2 .
\]
Here $E:\mathcal X_\delta\to\R^r$ is continuous and deterministic, $H$ is measurable and $B,t_0,\Sigma$ are fixed across this comparison. No other information about $X$ is available. This is a one-step information model. In particular the family with $B=0$ is reachable after two unrestricted input gradients. Take $G_1=\sqrt{N/\beta}$ and $G_2=-\beta G_1$ for $0<\beta,\rho<1$. Then $M_2=0$ and $S_2/(1-\rho^2)=N$.

\paragraph{Lower bound.}
Put $b=\sqrt{d\gamma_1}$ and choose $\delta$ small enough that $t_0-\delta b>\max_i(B_i^2+e)$. On the sphere $\anorm v=1$ in a leading $(r+1)$-dimensional eigenspace apply the Borsuk--Ulam theorem \citep{matousek2003} to $v\mapsto E(t_0\one+\delta\Sigma^{1/2}v)$. Some antipodes have the same code. The corresponding $X^\pm=t_0\one\pm\delta z$ have $z=\Sigma^{1/2}v$, $\anorm z^2\ge\gamma_{r+1}$ and $\|z\|_\infty\le b$. In both cases give the decoder the same random signs times $\sqrt{c(t_0-\delta b)}$. This common input law is admissible in both worlds and neither dense output clips. The average of the two squared errors is at least one quarter of the squared distance between the targets. The minimum absolute derivative of $x^{-1/2}$ over this scale interval gives
\[
 \risk_r\ \ge\ \frac{\omega^2c(t_0-\delta b)\delta^2}{4(t_0+\delta b)^3}\gamma_{r+1}.
\]
The use of a common fresh input matters because the decoder could otherwise infer part of the scale from the observation.

\paragraph{Upper bound.}
Let $\Pi_r$ project onto a leading $r$-dimensional eigenspace. Store the $r$ coefficients of $X-t_0\one$ in this basis. Decode with $\widehat X=t_0\one+\delta\Pi_r z$ and return $Z_{1/\widehat X}$. Both $X$ and $\widehat X$ lie in $[t_0-\delta b,t_0+\delta b]^d$. Clipping is nonexpansive. Using the maximum absolute derivative of $x^{-1/2}$, the input moment constraint and $\anorm{(I-\Pi_r)z}^2\le\gamma_{r+1}$ gives
\[
 \risk_r\ \le\ \frac{\omega^2c(t_0+\delta b)\delta^2}{4(t_0-\delta b)^3}\gamma_{r+1}.
\]
The two estimates have the same second-order term for fixed dimension. If $\gamma_{r+1}=0$ the reconstruction is exact. This is a continuous state dimension bound, independent of finite-precision storage conventions.

\section{Designing normalized gains}\label{app:general}
\subsection{Beyond partitions}
Let $F=TL$ be a collection of nonnegative averages computable from the stored measurements, with $F\one=\one$ and every coordinate covered. Let $\pi$ give positive weights summing to one to these averages and put $y=FX=F(B^2)+T(LN)+e\one$. For $p>0$ define
\[
 A_{F,p}=\frac{d\,F^\top(\pi\odot y^{-p})}{\pi^\top y^{1-p}} .
\]
This vector is positive, belongs to the row space of $L$ and has $\avgip{A_{F,p}}{X}=1$ by direct substitution. Convex combinations of such vectors retain these three properties. For one partition assign each averaging row the weight $|g|/d$ of its group. Then $A_{F,p}$ is Eq.~\eqref{eq:partition}. Including a separate constant component requires the global mean. For example, a block implementation stores one residual mean per block, reconstructs the same residual value at every coordinate of the block, and can still keep $B_i^2$ at full resolution. Arbitrary signed linear measurements need not directly supply positive averages. The recovery formula remains valid for them, while this construction requires the stated conditions on $F$.

\subsection{Proof of Theorem~\ref{thm:response}}\label{app:family-proof}
Let $P_{\mathcal G}$ project to vectors constant in each group. For $X=t_0\one+\delta z$, the group means lifted back to coordinates are $t_0\one+\delta P_{\mathcal G}z$. The denominator in Eq.~\eqref{eq:partition} is $t_0^{1-p}+(1-p)t_0^{-p}\delta\bar z+O(\delta^2)$. Thus
\[
 T_{\mathcal G,p}(X)=t_0^{-1}\one-\delta t_0^{-2}
 \left[P_0+p(P_{\mathcal G}-P_0)\right]z+O(\delta^2).
\]
Consequently Eq.~\eqref{eq:family} has the expansion $A=t_0^{-1}\one-\delta t_0^{-2}Tz+O(\delta^2)$, where
\[
 T=P_0+(1-\alpha)p\sum_\ell w_\ell(P_{\mathcal G_\ell}-P_0).
\]
The strict clipping margin makes the first branch of the minimum in Eq.~\eqref{eq:direct-risk} active for sufficiently small $\delta$. Expanding $\sqrt{AX}$, the worst error at a fixed $z$ becomes
\[
 \frac{\omega^2c\delta^2}{4t_0^2}\anorm{(I-T)z}^2+O(\delta^3).
\]
The remainder is uniform on the compact set of perturbations. In general the worst coefficient over $v$ is $\|(I-T)\Sigma^{1/2}\|_{\rm op}^2$. This gives a design criterion for the weights and exponent given a collection of partitions.

For equally weighted row and column partitions the centered projections are orthogonal and sum to $P_A$. Hence $T=P_0+s_p P_A$. In Eq.~\eqref{eq:axes}, $\anorm{(I-T)\Sigma^{1/2}v}^2=(1-s_p)^2\gamma_A\anorm{P_Av}^2+\gamma_I\anorm{P_Iv}^2$. Allocate all the squared radius to the larger coefficient. This proves Eq.~\eqref{eq:bestresponse}. The minimizers in this family form the interval $|1-s_p|\le\sqrt{\gamma_I/\gamma_A}$. The default is one possible minimizer, with a fixed floor and no inverse-mean reduction. For $k$ tensor axes with mutually orthogonal centered main effects, choosing $w_\ell=1/k$, $\alpha=0$ and $p=k$ likewise matches the first-order dense response on their sum. Its independent summary dimension is $1+\sum_{\ell=1}^k(n_\ell-1)$ for axis lengths $n_\ell$.

\paragraph{Independent numerical check.}
For Figure~\ref{fig:response} take $(\gamma_0,\gamma_A)=(2,1)$, $\gamma_I\in\{0.1,0.25,0.5,0.5625,0.8,1\}$, $t_0=c=\omega=1$ and $\tau=2$. Evaluate the clipped response at $X=\one+\Sigma^{1/2}v$ and $D=\sqrt X$, which attains the local error bound. Compute the Jacobian of the response difference at $v=0$ by central differences of step $10^{-5}$ along all 20 basis directions. Four times its largest squared singular value gives the plotted coefficient, without selecting an extremal direction in advance. Across four rules including the global reciprocal and six ratios, the maximum absolute discrepancy from the analytic coefficients was below $3\times10^{-10}$. This checks the expansion for specific gains. The lower bound for arbitrary continuous encoders follows from Appendix~\ref{app:state-proof}.

\paragraph{Failure away from a common scale.}
Take a $6\times2$ scale with five constant rows of value one and a final row of value $0.01$. With $\omega=c=1$ and $\tau=2$, Eq.~\eqref{eq:direct-risk} gives $0.04446$ for default Marc, $0.01583$ for $p=1,\alpha=0$, and $0.11586$ for $p=2,\alpha=0$. The inverse square allocates too much energy to the small row. The same unit budget permits all three outcomes.

\subsection{From the correction to an objective change}\label{app:transfer}
The log gap of a unit-budget gain controls the discrepancy. With $Y=AX$ and $\bar Y=1$ we have
\[
 \mathcal E(A,X)\le\omega^2 c\,\av(\sqrt Y-1)^2
 \le\omega^2 c\,\av(Y-1-\log Y)=-\omega^2 c\,\av\log Y .
\]
The second inequality follows from $\log u\le u-1$ at $u=\sqrt Y$. For the full step put $U_*=B/\sqrt X+Z_*$, $H=P-B/\sqrt X$ and $J=Z_A-Z_*$. The realized error is $\anorm H^2+\anorm J^2+2\avgip{H}{J}$. For $Q=\E\|U_t-U_*\|_2^2$, the triangle inequality in mean square gives $\sqrt Q\le\|H\|_2+\sqrt{d\mathcal E(A,X)}$. At a common starting point $w$ and step size $\eta>0$, smoothness at the dense endpoint and Cauchy--Schwarz give
\[
 \E[f(w-\eta U_t)-f(w-\eta U_*)]
 \le\eta\sqrt{Q\,\E\|\nabla f(w-\eta U_*)\|_2^2}
 +\tfrac12 L_f\eta^2Q
\]
for an $L_f$-smooth objective $f$. A dense step need not be a descent step. This comparison explains why neither a better reconstruction alone nor a smaller correction error guarantees better training performance.

\section{Conditional Noise and the Direction Envelope}
\label{app:noise}
\subsection{Proof of Lemma~\ref{lem:var}}
\begin{proof}
Condition on $\F_{t-1}$, and fix a coordinate at $t\ge2$. Set $X=G_{t,ij}$, $b=B_{ij}$, $k=\omega_t K_{ij}$, and $p=P_{ij}$. The last three quantities are constants under the conditioning. Let $X'$ be an independent draw from the same conditional distribution. For $\phi(x)=\clip_{[-\tau,\tau]}(k(x-b))$, the conditional independent-copy identity and the Lipschitz constant $|k|$ give
\[
\Var(p+\phi(X)\mid\F_{t-1})
=\tfrac12\E[(\phi(X)-\phi(X'))^2\mid\F_{t-1}]
\le\tfrac12 k^2\E[(X-X')^2\mid\F_{t-1}]
=k^2\nu_{t,ij}.
\]
Also $\Var(\phi(X)\mid\F_{t-1})\le\E[\phi(X)^2\mid\F_{t-1}]\le\tau^2$. Take the smaller bound. The history term itself has zero conditional variance. The independent copy is a device in the proof; the algorithm never draws it.
\end{proof}
Summing coordinate variances controls the trace of the conditional covariance without assuming independent entries. For example, if an additional calibration condition $\ip{K^2}{\nu_t}_{\av}\le cH_N$ holds, the mean conditional coordinate variance is at most $c\omega_t^2 H_N$. The algorithm does not impose this condition. If past gradients are all zero and the next batch is a random sign, then $H_N=0$ while the innovation has positive variance. Conversely a deterministic gradient switch can produce nonzero stored residuals and zero fresh variance.

\paragraph{A cost of clipping.}
At a zero history with $k>0$, take a scalar innovation before clipping equal to $2\tau$ with probability $1/3$ and $-\tau$ otherwise. Its conditional mean is zero. Its conditional mean after clipping is $-\tau/3$. A sample-wise amplitude bound or a variance bound alone cannot establish descent. This is the bias issue that also arises in stochastic gradient clipping \citep{mai21a,koloskova23a}.

\subsection{Proof of Corollary~\ref{cor:bound}}
\begin{proof}
At step one $\sqrt{\max(G_{1,ij}^2,\av G_1^2)+e}\ge |G_{1,ij}|$. At every later step $\widetilde N\ge0$ gives $|P_{ij}|\le1$. The absolute value of the clipped summand is bounded by $\tau$. Apply the triangle inequality coordinatewise. A weight-decay displacement $-\eta_t\lambda W_{t-1}$ lies outside this envelope.
\end{proof}

\section{Descent With a Predictable Historical Scale}
\label{app:descent}
We prove Proposition~\ref{prop:station} for the actual two-channel update. Let $h_t=\nabla F(w_{t-1})$, and denote $\|Z\|_{\mathsf L^2}=(\E\|Z\|_2^2)^{1/2}$ for a random vector. Assume the conditions of the proposition: $F$ is lower bounded and $L$-smooth, $\|G_t\|_\infty\le g_*$ almost surely, $\|G_t-h_t\|_{\mathsf L^2}\le\delta_g$, and steps are constant. Both clocks are fixed in $[0,1)$. We begin with $\lambda=0$ and bound each term that separates $U_t$ from a positively scaled gradient.

\subsection{The Historical Multiplier Has a Spectral Floor}
For $t\ge2$ let $\hist_t$ be diagonal with entries $(B_{ij}^2+\widetilde N_{ij}+e)^{-1/2}$ on a matrix and $(B_i^2+N_i+e)^{-1/2}$ on a vector. Thus $P=\hist_tB$. Let $q$ be the largest of $1$ and the smaller matrix dimensions across the optimized blocks. Then, pathwise,
\begin{equation}
\gamma I\preceq\hist_t\preceq e^{-1/2}I,\qquad
\|K\|_\infty\le e^{-1/2},\qquad
\gamma=[g_*^2(1+4\beta q)+e]^{-1/2}.
\label{eq:floor}
\end{equation}
Indeed, $B$ is a convex combination of past gradients; raw $M$ has a remaining weight on zero. Both are bounded entrywise by $g_*$. The corrected latent $N$ averages $\beta(G_s-M_{s-1})^2$, so $0\le N_{ij}\le4\beta g_*^2$. Each margin is therefore at most $4\beta g_*^2$. Moreover $R_i\le m\bar R$ and $C_j\le n\bar R$. For positive $\bar R$ these inequalities imply
$\widetilde N_{ij}\le\min(mC_j,nR_i)\le4\beta g_*^2\min(m,n)$; when $\bar R=0$ it vanishes. The dense fallback obeys the same estimate with $q=1$ locally. This proves the two bounds on $\hist_t$. Each component of $K^2$ is a convex combination of reciprocals of numbers at least $e$, proving the remaining bound. In particular the lower multiplier bound uses an upper bound on observed energy; a positive stabilizer by itself gives only the upper multiplier bound.

\subsection{Tracking the Moving Gradient}
The step envelope gives $\|w_s-w_{s-1}\|_2\le\eta D$ for $D=\sqrt{d}(1+\tau)$, including the first step. Set $p_{ts}=(1-\beta)\beta^{t-1-s}/(1-\beta^{t-1})$ for $1\le s<t$, with exponent zero interpreted as one. Then $B=\sum_{s<t}p_{ts}G_s$. Because the weights sum to one,
\[
\|B-h_t\|_{\mathsf L^2}
\le \sum_{s<t}p_{ts}\|G_s-h_s\|_{\mathsf L^2}
 +\sum_{s<t}p_{ts}\|h_s-h_t\|_{\mathsf L^2}
\le\delta_g+L\eta D\sum_{s<t}p_{ts}(t-s).
\]
The final weighted lag is the mean of a geometric random variable on $\{1,2,\ldots\}$, with success probability $1-\beta$, conditioned on a value at most $t-1$. It is at most $1/(1-\beta)$ (also valid for $\beta=0$). Hence $\|B-h_t\|_{\mathsf L^2}\le\delta_g+L\eta D/(1-\beta)$. This estimate allows biased inputs; it uses no cancellation of past oracle errors.

\subsection{Proof of Proposition~\ref{prop:station}}
\begin{proof}
Coordinatewise clipping fixes zero and is nonexpansive. Since $0<\omega_t\le1$, Equation~\eqref{eq:floor} and the tracking estimate imply
\begin{align}
\|U_t-\hist_t h_t\|_{\mathsf L^2}
&\le e^{-1/2}\|B-h_t\|_{\mathsf L^2}
  + e^{-1/2}\|G_t-B\|_{\mathsf L^2}\nonumber\\
&\le e^{-1/2}\{2\|B-h_t\|_{\mathsf L^2}+\delta_g\}
 \le e^{-1/2}\{2L\eta D/(1-\beta)+3\delta_g\}=:s .
\end{align}
Put $z_t=U_t-\hist_t h_t$. Young's inequality gives the pathwise descent estimate
\[
 h_t^\top U_t\ge\gamma\|h_t\|_2^2-\|h_t\|_2\|z_t\|_2
 \ge \tfrac{\gamma}{2}\|h_t\|_2^2-\tfrac{1}{2\gamma}\|z_t\|_2^2 .
\]
By smoothness, $F(w_t)\le F(w_{t-1})-\eta h_t^\top U_t+L\eta^2D^2/2$. Take expectations, sum from $t=2$ through $T$, use $\E F(w_T)\ge F_*$ and divide by $\gamma\eta(T-1)/2$. This yields
\[
\frac{1}{T-1}\sum_{t=2}^T\E\|\nabla F(w_{t-1})\|_2^2
\le \frac{2(\E F(w_1)-F_*)}{\gamma\eta(T-1)}
 +\frac{L\eta D^2}{\gamma}+\frac{s^2}{\gamma^2}.
\]
Starting at $w_1$ handles the special first update exactly. For a fixed initial point its gap is at most $F(w_0)-F_*+\eta D\|\nabla F(w_0)\|_2+L\eta^2D^2/2$. The bound is also the expected squared gradient at an independently and uniformly sampled iterate from $w_1,\ldots,w_{T-1}$. Substitute $\eta\asymp T^{-1/2}$ and $\delta_g^2=O(T^{-1/2})$ to obtain the stated decay.
\end{proof}

\paragraph{Nonzero decoupled decay.}
Let $\lambda>0$, $0<\eta\lambda\le1$ and suppose $\|w_0\|_2\le W$ for a deterministic $W\ge D/\lambda$. The update implies $\|w_t\|_2\le(1-\eta\lambda)W+\eta D\le W$ by induction. Use $D_\lambda=D+\lambda W$ for the displacement bound. In the tracking step replace $D$ by $D_\lambda$. The error of the full direction relative to $\hist_t h_t$ has $\mathsf L^2$ norm at most
\[
s_\lambda=e^{-1/2}\{2L\eta D_\lambda/(1-\beta)+3\delta_g\}+\lambda W .
\]
The same proof gives the displayed stationarity bound with $D_\lambda,s_\lambda$. This is a bound for \emph{the unregularized objective} and retains a shrinkage term. A scalar $\ell_2$ penalty inside the historical preconditioner would generally define a different recursion. Tighter parameter-dependent radii can be used whenever they are established independently.

\paragraph{Sample complexity and limitations.}
With $b$ independent unbiased gradients per step, bounded single-sample total variance $\sigma^2$ and the required input envelope, $\delta_g\le\sigma/\sqrt b$. Choosing $b\asymp\sqrt T$ spends $O(T^{3/2})$ individual gradient evaluations over $T$ steps. Thus the iteration rate in Proposition~\ref{prop:station} is not an improved stochastic-oracle complexity result. A fixed error bound permits a nonvanishing term of order $\delta_g^2/e$ inside $s^2$. Sharper small-batch guarantees would require controlling how the mean of the clipped innovation aligns with the objective gradient over time. The finite-variance lemma alone does not provide this control.

\subsection{Fixed Batches Under Relative Oracle Error}
\label{app:relative}
A constant-batch regime can give exact stationarity if stochastic error vanishes with the gradient. Retain the bounded-input, smoothness and zero-decay conditions of Proposition~\ref{prop:station} and replace the absolute error assumption by
\[
\E\|G_t-h_t\|_2^2\le \theta^2\,\E\|h_t\|_2^2 \quad(1\le t\le T).
\]
This is a relative error condition on the actual optimizer input. For an unbiased oracle it is a small relative variance condition of the kind motivated by interpolation \citep{vaswani2019}. Define $a_\beta=1+2/\sqrt{1-\beta}$, $\ell=L\eta D/(1-\beta)$, and $r=2a_\beta^2\theta^2/(e\gamma^2)$. If $r<1$, then, for $n_T=T-1$,
\begin{equation}
(1-r)\frac{1}{n_T}\sum_{t=2}^{T}\E\|h_t\|_2^2
\le\frac{2\Delta_1}{\gamma\eta n_T}+\frac{L\eta D^2}{\gamma}
   +\frac{8\ell^2}{e\gamma^2}+\frac{r}{n_T}\E\|h_1\|_2^2 .
\label{eq:relative}
\end{equation}
Thus $\eta\asymp T^{-1/2}$ gives $O(T^{-1/2})$ in squared stationarity with a fixed batch satisfying the relative error condition. The sufficient threshold is conservative; a tiny $e$ can make it restrictive even when training is well behaved.

\begin{proof}
For a time-indexed random vector let $\|Z_{i:j}\|_\Sigma^2=\sum_{t=i}^j \E\|Z_t\|_2^2$ and set $\epsilon_t=G_t-h_t$. By convexity,
\[
\sum_{t=2}^T\E\Big\|\sum_{s<t}p_{ts}\epsilon_s\Big\|_2^2
\le\sum_{s=1}^{T-1}\E\|\epsilon_s\|_2^2\sum_{t=s+1}^T p_{ts}
\le (1-\beta)^{-1}\|\epsilon_{1:T}\|_\Sigma^2 .
\]
The last bound follows from $p_{ts}\le\beta^{t-1-s}$. Let $B_t$ denote the historical $B$ used at step $t$. The gradient drift in $B_t-h_t$ is bounded pathwise by $\ell$, so
$\|(B-h)_{2:T}\|_\Sigma\le(1-\beta)^{-1/2}\|\epsilon_{1:T}\|_\Sigma+\sqrt{n_T}\ell$.
As in the preceding proof, $z_t=U_t-\hist_t h_t$ satisfies
\[
\|z_{2:T}\|_\Sigma\le e^{-1/2}
\bigl(a_\beta \theta\|h_{1:T}\|_\Sigma+2\sqrt{n_T}\ell\bigr).
\]
Squaring with $(u+v)^2\le2u^2+2v^2$ bounds the total error. Substitute it in the summed smooth descent inequality, split $\|h_{1:T}\|_\Sigma^2=\E\|h_1\|_2^2+\|h_{2:T}\|_\Sigma^2$, and move $r\|h_{2:T}\|_\Sigma^2$ to the left. Division by $n_T$ gives \eqref{eq:relative}.
\end{proof}

\section{Tensor Shapes and State Accounting}
\label{app:impl}
For vectors or scalars, keep a dense accumulator $s_t=\rho s_{t-1}+(1-\rho)\beta(G_t-M_{t-1})^2$. At $t\ge2$ set $N=s_{t-1}/(1-\rho^{t-1})$, $v=B^2+N$, and use
\[
P_i=B_i(v_i+e)^{-1/2},\qquad
K_i^2=\alpha/(\av v+e)+(1-\alpha)/(v_i+e).
\]
The first step, clipped innovation, and writeback otherwise agree with the matrix method. The budget becomes $\alpha\,\av v/(\av v+e)+(1-\alpha)\av[v/(v+e)]\le1$. For matrices, one dense pass after the first step can read $W,M,G$, accumulate the row and column sums of $M_t^2$ and $(G_t-M_{t-1})^2$, and write $W_t,M_t$. Reductions update the margins and prepare the scales for the next step. The initial pass additionally needs the global mean of $G_1^2$. Fused reductions, temporary buffers and mixed-precision master weights should be counted explicitly when comparing measured bytes; they do not enter the algebraic state-size identity.

\subsection{Exact state dimension for the matrix rule}\label{app:exact-state}
Fix $d=mn$, $0<\beta,\rho<1$, $\tau\in(0,\infty)$, $e>0$ and $0\le\alpha<1$. Only the clock, shape and algorithm constants are free. All information from past gradients must pass through a deterministic continuous code of $k$ real numbers. The decoder must return the exact direction in Eq.~\eqref{eq:update} for every next real gradient. It has no access to weights, saved gradients or uncounted caches carrying additional history.

\paragraph{An open set of histories.}
Just before the third update, the bias-corrected variables obey
\[
 B=\frac{\beta G_1+G_2}{1+\beta},\qquad
 N=\frac{\beta}{1+\rho}\big[\rho G_1^2+((1+\beta)B-G_1)^2\big].
\]
For any $N>N_{\min}=\beta\rho(1+\beta)^2 B^2/(1+\rho)^2$, a continuous choice of inputs is
$G_1=(1+\beta)B/(1+\rho)+\sqrt{(N-N_{\min})/\beta}$ and $G_2=(1+\beta)B-\beta G_1$. Allow $B$ to vary near zero and $N$ near a positive constant matrix within the additive subspace. This gives a $d+m+n-1$ dimensional open parameter set of reachable histories.

\paragraph{Distinguishing histories.}
For each coordinate the two breakpoints of the direction as a function of the next gradient are $B_i\pm\tau/(\omega_3\sqrt{A_i})$. Identical direction maps imply identical $B$ and $A$. Represent Eq.~\eqref{eq:gain} by the averaging matrix $F$ of Appendix~\ref{app:general} with $p=1$, using weights $\alpha$ for the global mean, $(1-\alpha)/(2m)$ for each row and $(1-\alpha)/(2n)$ for each column. Omit a zero-weight global row. For two scales $X,Y$,
\[
 \avgip{A(X)-A(Y)}{X-Y}=-\sum_j\pi_j\frac{(F(X-Y))_j^2}{(FX)_j(FY)_j}.
\]
Equal gains imply equal means. When $B$ is fixed this determines $N$ within the additive subspace, since $F$ is injective on its row space. The code must therefore be injective on the open parameter set. If $k<d+m+n-1$, restricting it to a small $k$-sphere there contradicts Borsuk--Ulam. Conversely, the momentum and all row means plus all but one column mean suffice, as the omitted margin is determined by the common total. The bound concerns continuous real variables, not bits or arbitrary optimizers.

\section{Comparison of Assumptions with Prior Theoretical Guarantees}
\label{app:scope}
\paragraph{Sample access and progress measures.}
Lemma~\ref{lem:var} concerns a single update conditioned on the optimizer state. Finite-sum methods can control estimation error across an epoch by revisiting components \citep{zhou18c,hu18b,kulunchakov19a}. A variance bound at one history supplies no such recursion. Oracle lower bounds also distinguish ordinary stochastic gradients from oracles with additional smoothness or coupled queries \citep{arjevani2023}. Proposition~\ref{prop:station} measures the squared gradient of a smooth objective. Generalized smoothness and nonuniform smoothness can justify different analyses of preconditioning \citep{oikonomidis25a,vaswani26a}. Here smoothness enters twice, when converting step length to gradient drift and when upper-bounding the one-step change in $F$.
 
\paragraph{Assumptions in adaptive step-size analyses.}
A stochastic Polyak step uses loss information in addition to a gradient \citep{loizou2021,orvieto2022decsps}. Stochastic line searches test proposed steps, with particularly favorable behavior in interpolation regimes \citep{vaswani2019,paquette2020}. Combinations of Polyak steps and line search, or explicit noise-adaptive acceleration, use further information to adjust the step size \citep{jiang2023adasps,vaswani22a}. Our rate fixes the step size across a run. Increasing the batch size can change computation and communication costs differently \citep{yu19c}. A noise scale measured in a dual norm can also depend on the geometry of a sign or spectral optimizer \citep{naganuma26a}. These distinctions motivate stating both the measured quantity and the cost in samples after Proposition~\ref{prop:station}.

\paragraph{Bounds under heavy tails.}
Tail-index measurements and multiplicative-noise models have motivated studying stochastic optimization beyond bounded inputs \citep{simsekli19a,hodgkinson21a}. High-probability rates under heavy tails require assumptions on moments and a suitable estimator \citep{li22q}. Clipping has been analyzed for adaptive norm methods and implemented with adaptive thresholds for language-model training \citep{chezhegov25a,wang26dg}. AdaGrad has also been studied directly under heavy-tailed noise \citep{liu26f}. The amplitude conclusion here survives even a very large input. Proposition~\ref{prop:station} explicitly assumes a bounded input in order to lower-bound the historical multiplier. Outlier protection of an individual step does not remove this dependence from the proof.

\paragraph{Direction geometry and generalization.}
Adaptive methods can change saddle escape \citep{staib19a}. Spectral and block-diagonal preconditioners use Hessian information or coordinate blocks to shape steps \citep{mendler-dunner20a,doikov24a}. No Hessian estimation is involved in the marginal budget identity. Likewise the implicit bias of Adam and the norm-constrained interpretation of AdamW concern trajectories and their limiting solutions \citep{cattaneo24a,xie24e}. The choice of decay can interact with training horizon and model size \citep{wang25b}. Bound~\eqref{eq:floor} addresses the local size of a multiplier and is insufficient to identify such a limiting solution.

\paragraph{Scope of frozen-state variance diagnostics.}
Experiments with structured gradient covariance and with stochastic-gradient noise have found its effects sensitive to training regime \citep{noisegeometry,smith20a,sclocchi23a,vyas24a}. Positive--negative momentum deliberately alters gradient noise, and other work studies how momentum changes generalization \citep{xie21h,jelassi22a}. Even two updates with identical coordinate variances may have different cross-coordinate covariances, drift and test loss. For Marc, a frozen-state experiment estimates the population quantity in Lemma~\ref{lem:var}. Training curves on independent runs are required for claims about optimization quality.

\section{Additional Experimental Details and Extended Results}\label{app:experiments}

We match initialization, data order and evaluation within each paired seed. State counts include persistent caches. Full training peaks include weights, gradients, activations and temporary buffers. We report isolated optimizer timings separately.

\subsection{Reference traces for scale reconstruction and clipping}\label{app:trace}
\begin{figure}[!ht]
\centering
\includegraphics[width=.92\linewidth]{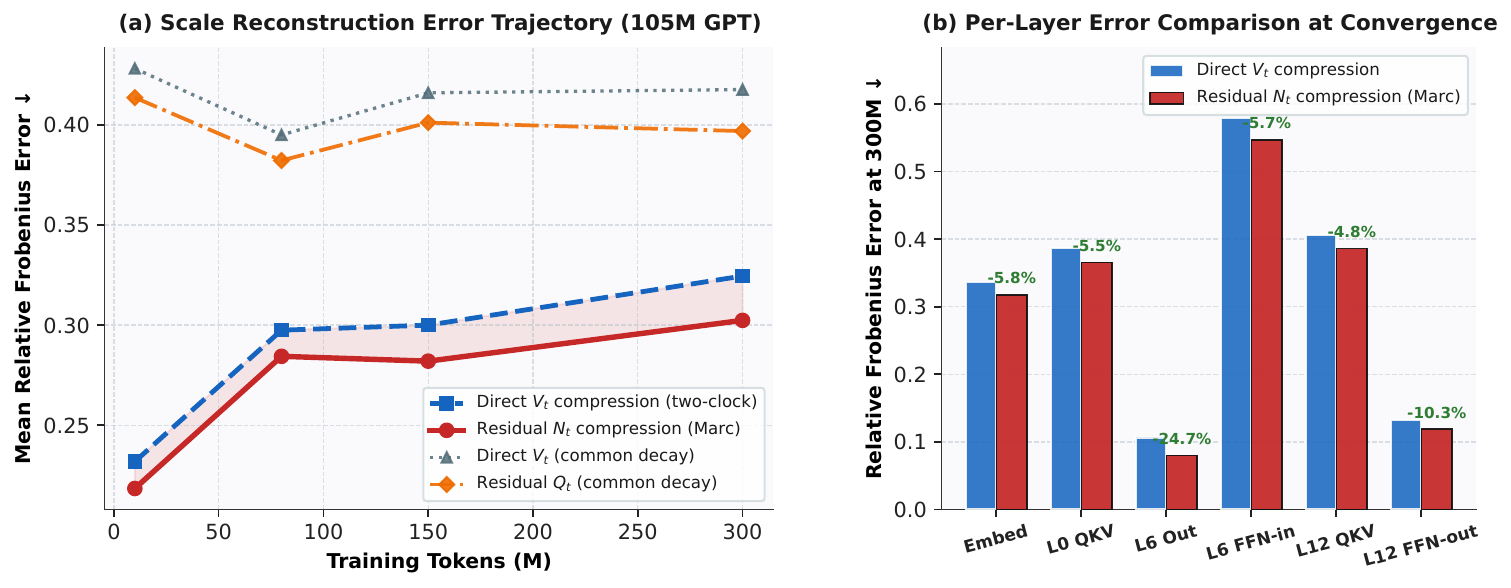}
\caption{Scale reconstruction error on a 105M GPT trajectory across six matrices at four checkpoints. Two-clock curves compare $B^2+\recon(N)$ and $\recon(B^2+N)$ against $B^2+N$, where $\recon$ is the product of row and column means divided by the global mean. Common-decay curves target $V_t$. The right panel gives per-layer errors at 300M tokens.}
\label{fig:residual-vs-v}
\end{figure}

The reference traces in Table~\ref{tab:trace} precede the expanded diagnostic study in Appendix~\ref{app:fixed}. Both studies use the same six matrices. We report them separately because their probe batches and checkpoint grids differ. The 105M and 225M GPT reference traces each use seed 22, $8{,}192$ tokens per step and a peak learning rate of $3\times10^{-4}$. We record the embedding matrix, the joint query, key and value projections in blocks 0 and 12, the attention output and first feed-forward projection in block 6, and the second feed-forward projection in block 12. For each matrix we compare two errors relative to $\|B^2+N\|_F$, using the reconstructions in Figure~\ref{fig:residual-vs-v}. The budget comparison holds $A$ fixed and replaces only $N$ by its product-of-margins estimate.

At each checkpoint we hold the parameters and state fixed for 64 batches. After global gradient norm clipping at one, we compute both versions of the correction on the same gradients. The clipped fraction counts entries over all batches. The 225M trace is a separate diagnostic run and contributes no additional seed to the paired comparison. The variance reduction is one minus the ratio of the mean coordinate sample variances after and before clipping. Each variance is computed across batches with divisor 63. Table~\ref{tab:trace} shows that infrequent clipping can have a large effect on the embedding update.

\begin{table}[!ht]
\centering\small
\caption{One diagnostic trajectory per model. Reconstruction errors are unweighted means over six matrices. Budget error is the largest relative difference over those matrices. The final two columns refer only to the embedding matrix.}
\label{tab:trace}
\begin{tabular*}{.98\linewidth}{@{\extracolsep{\fill}}lrrrrr@{}}
\toprule
Model / tokens & Total fit & Residual fit & Budget error & Clipped & Variance reduction\\
\midrule
105M / 10M & .2318 & .2184 & $1.465\times10^{-7}$ & $0.0444\%$ & $62.01\%$\\
105M / 80M & .2975 & .2844 & $1.107\times10^{-7}$ & $0.0261\%$ & $21.56\%$\\
105M / 150M & .3000 & .2820 & $1.119\times10^{-7}$ & $0.0263\%$ & $20.38\%$\\
105M / 300M & .3245 & .3024 & $1.115\times10^{-7}$ & $0.0249\%$ & $14.94\%$\\
\midrule
225M / 10M & .2651 & .2507 & $1.873\times10^{-7}$ & $0.0400\%$ & $70.84\%$\\
225M / 80M & .2429 & .2302 & $6.253\times10^{-8}$ & $0.0238\%$ & $16.88\%$\\
225M / 150M & .2282 & .2055 & $6.316\times10^{-8}$ & $0.0219\%$ & $13.50\%$\\
\bottomrule
\end{tabular*}
\end{table}

\subsection{Fixed-history tests of the three design choices}\label{app:fixed}
\paragraph{Protocol.}
We instrument two new trajectories of the PyTorch reference at seed 22. Only Marc updates the weights. The 105M model takes 36,621 steps with cosine decay and the 225M model takes 18,310 steps with WSD. Both use 8,192 targets per step, a peak rate of $3\times10^{-4}$ and zero weight decay. For each of the six matrices in Appendix~\ref{app:trace}, an observer accumulates the full $S_t$ in Eq.~\eqref{eq:latent}. The observer is excluded from all deployment measurements. These trajectories provide paired counterfactuals at a fixed history and do not enter the training seed counts.

At each checkpoint we hold weights and optimizer state fixed and recompute gradients on 64 batches of 8,192 targets. We sample 64 distinct windows from 4,096 candidates starting at token offset 520M, disjoint from the training prefixes, and reuse these batches at every checkpoint. We clip each full-model gradient to unit norm before extracting its six matrices. The extra $524{,}288$ gradient targets per checkpoint induce no parameter update. The 72 matrix--checkpoint observations are correlated. All reported averages over them are descriptive.

\paragraph{1. Reconstruction and the full update.}
For checkpoint $t$, use the state after step $t$ to evaluate the correction at $t+1$. The dense reference uses $P_*=B/\sqrt X$ and $Z_*=Z_{1/X}$, with $X=B^2+N+e$. For a candidate $V$ and its target $V_*$ on the same batches, define
\[
 \widehat R(V)=
 \frac{\sum_{b=1}^{64}\anorm{V_b-V_{*,b}}^2}
      {\sum_{b=1}^{64}\anorm{V_{*,b}}^2}.
\]
We evaluate $V=Z_A$ or $V=P+Z_A$ and average the resulting ratios with equal weight per matrix and checkpoint. The innovation numerator divided by 64 estimates Eq.~\eqref{eq:error}. Its unnormalized mean is $0.00244$ for Marc and $0.00405$ for the shuffled control. The comparator for the history uses $B/\sqrt{\max\{B^2,\recon(B^2+N)\}+e}$ with the same Marc gain.

\begin{table}[!ht]
\centering
\caption{Dense observer measurements by checkpoint. Each row averages six matrices. Scale columns give relative Frobenius error before the coordinate floor. Full columns compare $\widehat R(P+Z_A)$ at fixed Marc gain. The remaining columns give $\widehat R(Z_A)$ with innovation clipping. Tokens are rounded to millions.}
\label{tab:extended-traces}
\small\setlength{\tabcolsep}{3.3pt}
\begin{tabular*}{\linewidth}{@{\extracolsep{\fill}}lrr rrrr rrrrr@{}}
\toprule
&&&\multicolumn{2}{c}{Scale}&\multicolumn{2}{c}{Full update}&\multicolumn{5}{c}{Innovation}\\
\cmidrule(lr){4-5}\cmidrule(lr){6-7}\cmidrule(l){8-12}
GPT & Tok. & Step & Total & Resid. & Total & Resid. & Global & Marc & Axes & $A^{(2)}$ & Pointwise\\
\midrule
105M & 10 & 1221 & 0.2326 & 0.2187 & 0.0792 & 0.0646 & 0.3091 & 0.1697 & 0.0955 & 0.1349 & 0.0270\\
105M & 40 & 4883 & 0.2887 & 0.2690 & 0.0676 & 0.0599 & 0.3573 & 0.2124 & 0.1188 & 0.1655 & 0.0130\\
105M & 80 & 9766 & 0.2929 & 0.2800 & 0.0765 & 0.0678 & 0.3951 & 0.2318 & 0.1338 & 0.1924 & 0.0131\\
105M & 100 & 12208 & 0.2922 & 0.2791 & 0.0736 & 0.0637 & 0.3926 & 0.2302 & 0.1333 & 0.1963 & 0.0128\\
105M & 150 & 18311 & 0.3007 & 0.2833 & 0.0729 & 0.0614 & 0.4048 & 0.2355 & 0.1362 & 0.2070 & 0.0125\\
105M & 225 & 27466 & 0.3166 & 0.2907 & 0.0733 & 0.0618 & 0.4144 & 0.2404 & 0.1396 & 0.2313 & 0.0124\\
105M & 300 & 36621 & 0.3221 & 0.3027 & 0.0747 & 0.0654 & 0.4077 & 0.2351 & 0.1358 & 0.2239 & 0.0126\\
\midrule
225M & 10 & 1221 & 0.2681 & 0.2549 & 0.0635 & 0.0513 & 0.2391 & 0.1382 & 0.0825 & 0.1283 & 0.0229\\
225M & 40 & 4883 & 0.3038 & 0.2839 & 0.0749 & 0.0664 & 0.3662 & 0.2406 & 0.1538 & 0.1868 & 0.0147\\
225M & 80 & 9766 & 0.2387 & 0.2268 & 0.1018 & 0.0892 & 0.4329 & 0.2803 & 0.1820 & 0.2217 & 0.0251\\
225M & 120 & 14649 & 0.2332 & 0.2184 & 0.1124 & 0.0926 & 0.4492 & 0.2832 & 0.1814 & 0.2284 & 0.0356\\
225M & 150 & 18310 & 0.2200 & 0.1980 & 0.1154 & 0.0910 & 0.4537 & 0.2804 & 0.1770 & 0.2437 & 0.0386\\
 
\bottomrule
\end{tabular*}
\end{table}

The average MSE of the history term alone drops from $0.001276$ to $0.000694$ ($45.6\%$). For the full update, the mean relative MSE falls from $0.07398$ to $0.06352$ at 105M and from $0.09361$ to $0.07812$ at 225M. The sole reversal in scale reconstruction occurs for the 225M embedding at 40M tokens. The relative Frobenius error increases from $0.44068$ to $0.44320$, yet the history MSE decreases from $0.001729$ to $0.001092$. The denominator in Eq.~\eqref{eq:history} makes the location of a reconstruction error consequential.

\paragraph{2. What the state determines.}
For Marc, the largest absolute deviation of $\avgip{A}{X}$ from one is $2.98\times10^{-7}$. At fixed $A$, the largest relative change in $H_N$ upon replacing $N$ by $\widetilde N$ is $7.43\times10^{-7}$. The pointwise gain instead normalizes $B^2+\widetilde N+e$ exactly. Evaluating this gain on $X$ gives budgets as high as $1.500$. Despite this difference, pointwise has the lowest relative innovation error among the four trained gain choices in every observation. Theorem~\ref{thm:margins} concerns recovery of a scalar functional, whereas Eq.~\eqref{eq:error} measures discrepancy of a vector.

\begin{figure}[!ht]
\centering
\includegraphics[width=.96\linewidth]{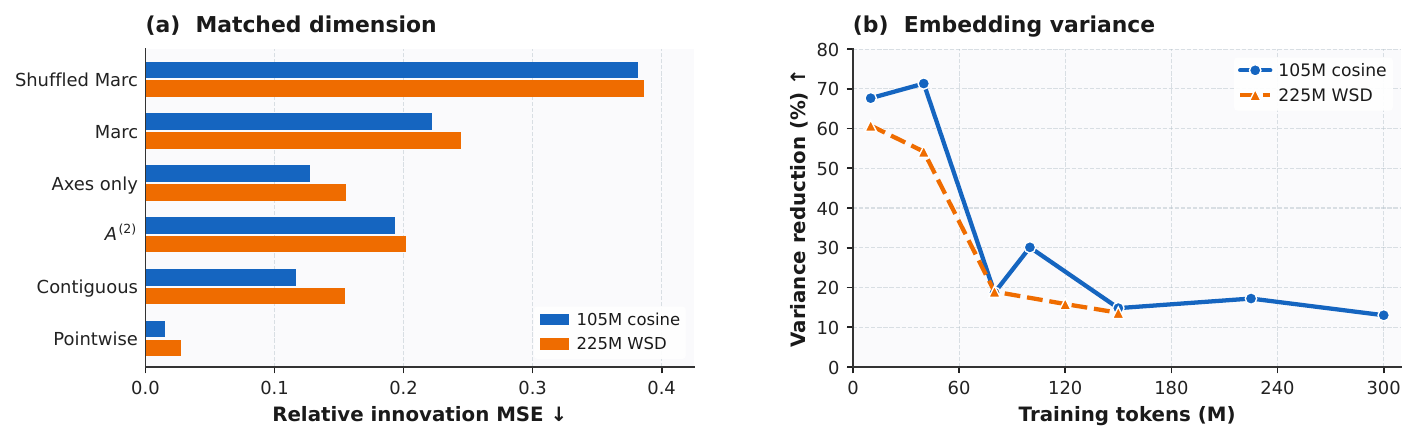}
\caption{State geometry and variance. (a) All methods use $m+n-1$ independent residual statistics conditional on $B$. Shuffled Marc uses the same formula after permuting coordinates. (b) Fractional reduction in the embedding innovation's mean coordinate sample variance after clipping, at fixed weights and state.}
\label{fig:budget-variance}
\end{figure}

\paragraph{Group design.}
For $k$ groups, we divide row-major coordinates into contiguous segments whose sizes differ by at most one. The random control applies a fixed permutation per matrix, forms identical groups, and restores the original order. Each group uses the reciprocal of its mean scale. For the shuffled matrix control, we reshape the same permuted coordinates to $m\times n$ and use Eq.~\eqref{eq:gain}. The fixed permutations are generated with seeds 8193--8198 in observer order. Counts refer to independent residual statistics given $B$, excluding the storage and execution cost of a permutation. Marc stores $m+n$ statistics in practice because the two sets of margins share the grand mean.

The original axes outperform shuffled axes in all 72 comparisons, reducing relative innovation MSE from $0.3815$ to $0.2222$ at 105M and from $0.3865$ to $0.2446$ at 225M. A row-only reciprocal gives $0.1044$ and $0.1441$ respectively, illustrating that a smaller summary can outperform a more conservative gain on this particular criterion. These are comparisons among specified summaries, with one fixed permutation per matrix. They do not estimate the infimum over continuous encoders in Theorem~\ref{thm:update-limit}.

\paragraph{Variance calibration.}
Let $\widehat\nu$ denote the coordinatewise sample variance of the clipped input gradients over the 64 frozen batches, using divisor 63. The smallest empirical constant covering all row and column ratios in Eq.~\eqref{eq:cal} is
\[
 \widehat c_{\rm marg}=\max\left\{\max_i\frac{(\row\widehat\nu)_i}{R_i},
 \max_j\frac{(\col\widehat\nu)_j}{C_j}\right\}.
\]
On the embedding, this value ranges from $158$ to $1.13\times10^5$. In contrast, $\avgip{A}{\widehat\nu}/H_N$ for Marc ranges from $0.317$ to $2.728$ across all 72 observations. The maximum over margins can therefore yield a loose bound on average variance. Clipping reduces embedding variance by $13.0\%$ to $71.3\%$ (Figure~\ref{fig:budget-variance}b). These empirical ratios use the same batches as the variance estimates. They provide no uniform guarantee for future gradients.

\paragraph{3. Local response and finite perturbations.}
Figure~\ref{fig:response} checks Eq.~\eqref{eq:bestresponse} on synthetic matrices with a maximum absolute discrepancy of $2.03\times10^{-10}$. To examine directions encountered in training, define $Y=X/\bar X-\one$ and $X_h=\one+hY$. For each squared gain $A$, write $K(X_h)=\sqrt{A(X_h)}$. We compare its unweighted error with that of the constant gain,
\[
 Q_h=\frac{\anorm{K(X_h)-X_h^{-1/2}}^2}{\anorm{\one-X_h^{-1/2}}^2},
 \qquad
 Q_{0^+}=\frac{(1-s_p)^2\anorm{P_A Y}^2+\anorm{P_I Y}^2}{\anorm{Y}^2}.
\]
The expression on the right follows from the first-order response in Theorem~\ref{thm:response} and orthogonality of $P_A$ and $P_I$. Taking $h=\min\{0.01,10^{-3}/\|Y\|_\infty\}$ gives a maximum absolute discrepancy of $2.12\times10^{-4}$ across the three gains and 72 directions. This algebraic test concerns the gain map on positive scales. It neither estimates the ellipsoid spectrum nor takes a supremum over conditional gradient laws.

\begin{table}[!ht]
\centering
\caption{Relative innovation MSE by matrix, averaged over 12 checkpoints across the two trajectories. Each unclipped error uses the corresponding unclipped dense target. The last column counts observations in which $A^{(2)}$ gives a smaller clipped innovation error than axes only.}
\label{tab:layer-response}
\small\setlength{\tabcolsep}{3pt}
\begin{tabular*}{\linewidth}{@{\extracolsep{\fill}}lrrrrrrr@{}}
\toprule
&\multicolumn{4}{c}{Clipped}&\multicolumn{2}{c}{Unclipped}&\\
\cmidrule(lr){2-5}\cmidrule(lr){6-7}
Matrix & Marc & Axes & $A^{(2)}$ & Pointwise & Axes & $A^{(2)}$ & Wins\\
\midrule
Embedding & 0.3378 & 0.2157 & 0.5179 & 0.0380 & 0.3085 & 14.6353 & 0/12\\
QKV, block 0 & 0.3867 & 0.2024 & 0.2321 & 0.0142 & 0.2020 & 0.2331 & 5/12\\
Attention output, block 6 & 0.0761 & 0.0379 & 0.0263 & 0.0009 & 0.0379 & 0.0263 & 12/12\\
FFN input, block 6 & 0.2256 & 0.1550 & 0.1730 & 0.0117 & 0.1689 & 0.2497 & 7/12\\
QKV, block 12 & 0.2787 & 0.1792 & 0.1539 & 0.0528 & 0.2029 & 0.1668 & 11/12\\
FFN output, block 12 & 0.0840 & 0.0446 & 0.0768 & 0.0025 & 0.0449 & 0.0771 & 6/12\\
 
\bottomrule
\end{tabular*}
\end{table}

At the local perturbation, $A^{(2)}$ has lower $Q_h$ than axes only in all 72 cases. At $h=1$, it does so in 30. On actual gradients, $A^{(2)}$ has lower clipped innovation MSE in 41 cases, but its mean relative MSE is higher ($0.1967$ versus $0.1391$). The embedding contributes disproportionately to the discrepancy (Table~\ref{tab:layer-response}). These comparisons isolate the effect of the gain on the next correction. They do not identify the contribution of an individual layer to final validation loss.

\subsection{Paired training with the same implementation}\label{app:matched}
\paragraph{225M GPT with WSD.}
We use the PyTorch reference for all nine runs, varying only the named rule within each seed. Each run takes $18{,}310$ steps of $8{,}192$ tokens with zero weight decay, $4.006$ bytes of state per parameter and a peak learning rate of $3\times10^{-4}$. Validation uses $3{,}764{,}560$ targets. We compute each difference against Marc-ref at the same seed. Table~\ref{tab:paired}a reports the mean and sample SD of these three differences. The 77 matched evaluations per run in Figure~\ref{fig:paired}a are correlated measurements of the same trajectory.

\begin{table}[!ht]
\centering\small
\caption{Final 225M validation NLL and within-seed differences. The fused row gives context for Table~\ref{tab:225m-vit}. It is excluded from the component contrasts.}
\label{tab:wsd-seeds}
\begin{tabular*}{.96\linewidth}{@{\extracolsep{\fill}}lrrrcrrr@{}}
\toprule
&\multicolumn{3}{c}{Validation NLL}&&\multicolumn{3}{c}{$\Delta$ relative to Marc-ref}\\
\cmidrule{2-4}\cmidrule{6-8}
Rule & Seed 22 & Seed 33 & Seed 44 && Seed 22 & Seed 33 & Seed 44\\
\midrule
Marc-ref & 3.61335 & 3.60920 & 3.60668 && 0 & 0 & 0\\
Total scale & 3.62280 & 3.61840 & 3.61851 && $+.00945$ & $+.00920$ & $+.01183$\\
Pointwise & 3.63407 & 3.62553 & 3.63601 && $+.02072$ & $+.01633$ & $+.02933$\\
\midrule
Marc (fused) & 3.61654 & 3.61287 & 3.61092 && -- & -- & --\\
\bottomrule
\end{tabular*}
\end{table}

The total-scale control uses $\max\{B^2,\recon(B^2+N)\}$ in place of $B^2+\widetilde N$ in Eq.~\eqref{eq:history}, before adding $e$. The maximum keeps the historical direction bounded. The floor is active on $0.292\%$, $0.323\%$ and $0.353\%$ of matrix entries at the last step. The pointwise control uses the reconstructed scale for the gain as well as the history. It also removes global mixing on vectors. Its performance therefore measures a concrete change of gain, including the vector rule. It does not isolate the effect of budget identifiability. The three differences per control are descriptive.

\paragraph{105M GPT with cosine decay.}
We compare three rules at each of two peak rates using seeds 7, 22 and 33, for 18 runs. Each run uses $6{,}102$ updates of $8{,}192$ targets, 3\% warmup, cosine decay to 10\% of peak, zero weight decay, $\tau=2$, and $4.008$ bytes of state per parameter. Development NLL is computed on the same $262{,}144$ held-out targets. This split is distinct from the long-run validation set. For each seed we pair the initialization, batch order and evaluation points across all methods. All runs reach the endpoint.

\begin{table}[!ht]
\centering\small
\caption{105M GPT after 50M tokens. Each $\Delta$ is relative to the Marc reference with the same seed and peak rate. Clip gives the fraction of innovation entries exceeding the threshold on the final update in units of $10^{-5}$.}
\label{tab:gain-details}
\begin{tabular*}{.96\linewidth}{@{\extracolsep{\fill}}rlrrrrrr@{}}
\toprule
&&\multicolumn{3}{c}{$1\times$ peak rate ($3\times10^{-4}$)}&\multicolumn{3}{c}{$4\times$ peak rate ($1.2\times10^{-3}$)}\\
\cmidrule(lr){3-5}\cmidrule(lr){6-8}
Seed & Rule & NLL & $\Delta$ & Clip & NLL & $\Delta$ & Clip\\
\midrule
7 & Marc & 4.410619 & -- & 4.19 & 5.130240 & -- & 10.42\\
7 & Axes only & 4.418878 & $+0.00826$ & 3.03 & 4.993787 & $-0.13645$ & 33.56\\
7 & $A^{(2)}$ & 4.449715 & $+0.03910$ & 2.18 & 4.996134 & $-0.13411$ & 8.40\\
\addlinespace[2pt]
22 & Marc & 4.411963 & -- & 3.95 & 5.186185 & -- & 6.69\\
22 & Axes only & 4.422042 & $+0.01008$ & 2.19 & 4.996600 & $-0.18958$ & 10.14\\
22 & $A^{(2)}$ & 4.441150 & $+0.02919$ & 1.84 & 5.007333 & $-0.17885$ & 5.40\\
\addlinespace[2pt]
33 & Marc & 4.414652 & -- & 4.21 & 4.894722 & -- & 10.24\\
33 & Axes only & 4.420204 & $+0.00555$ & 2.38 & 4.860784 & $-0.03394$ & 6.73\\
33 & $A^{(2)}$ & 4.445348 & $+0.03070$ & 2.21 & 5.062355 & $+0.16763$ & 6.94\\
 
\bottomrule
\end{tabular*}
\end{table}

\begin{table}[!ht]
\centering\small
\caption{Paired endpoint differences in 105M development NLL. Each entry gives the mean and sample standard deviation of three seed-level differences. Positive values favor the second rule.}
\label{tab:gain-contrasts}
\begin{tabular*}{.78\linewidth}{@{\extracolsep{\fill}}lrr@{}}
\toprule
Contrast & $1\times$ peak rate & $4\times$ peak rate\\
\midrule
Axes only $-$ Marc & $+0.00796\pm0.00228$ & $-0.11999\pm0.07912$\\
$A^{(2)}-$ axes only & $+0.02503\pm0.00587$ & $+0.07155\pm0.11268$\\
$A^{(2)}-$ Marc & $+0.03299\pm0.00534$ & $-0.04844\pm0.18846$\\
 
\bottomrule
\end{tabular*}
\end{table}

On matrices, the three rules use Eq.~\eqref{eq:gain} with $\alpha=1/2$ or $0$, or Eq.~\eqref{eq:square}. On vectors, both $\alpha=0$ rules use the dense reciprocal. The contrast between them isolates the matrix exponent. The contrast with Marc changes global mixing on both matrices and vectors. At the base rate, Marc gives the lowest seed-averaged NLL at all ten checkpoints and beats axes only at 26 of 30 seed--checkpoint pairs. At the higher rate, axes only has the lowest endpoint for every seed. The $A^{(2)}$ contrast with Marc changes sign on seed 33. Repeated evaluations along a training run are correlated.

\subsection{Training horizon and schedule at 105M}\label{app:schedules}
We compare Marc and pointwise on 105M GPT at 300M tokens. The two schedules share a peak rate of $3\times10^{-4}$, zero weight decay, a 3\% warmup, and the same 36,621 updates of 8,192 targets. Cosine decay reaches 10\% of peak at the end. WSD holds the peak rate through 80\% of training and then decreases it linearly to 10\%. We match seeds 22 and 33, initialization, and token order across schedules. Every endpoint is computed on $3{,}764{,}560$ validation targets.

\begin{figure}[!ht]
\centering
\includegraphics[width=.94\linewidth]{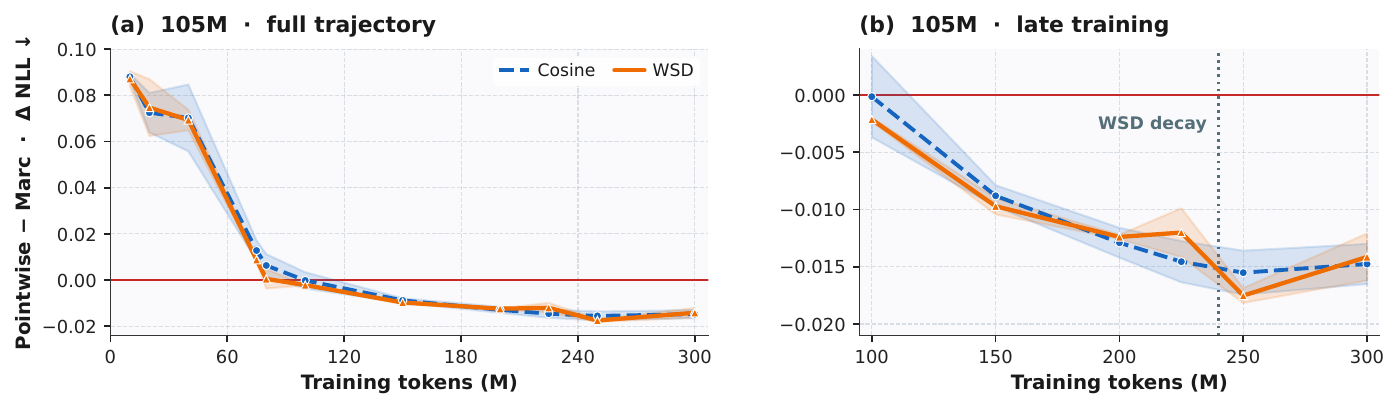}
\caption{Pointwise minus Marc validation NLL at 105M for two matched seeds. Lines and bands show the paired mean and one sample standard deviation. The right panel expands the late training interval. A positive value favors Marc.}
\label{fig:schedules}
\end{figure}

\begin{table}[!ht]
\centering\small
\caption{105M validation NLL at 300M tokens under two schedules. $\Delta$ denotes pointwise minus Marc. The last column summarizes the two within-seed differences.}
\label{tab:schedules}
\begin{tabular*}{.99\linewidth}{@{\extracolsep{\fill}}lrrrrrrr@{}}
\toprule
&\multicolumn{3}{c}{Seed 22}&\multicolumn{3}{c}{Seed 33}&\\
\cmidrule(lr){2-4}\cmidrule(lr){5-7}
Schedule & Marc & Pointwise & $\Delta$ & Marc & Pointwise & $\Delta$ & Mean $\pm$ SD\\
\midrule
Cosine & 3.52362 & 3.51010 & $-0.01352$ & 3.52924 & 3.51325 & $-0.01599$ & $-0.01476\pm0.00175$\\
WSD & 3.47367 & 3.46098 & $-0.01269$ & 3.48024 & 3.46465 & $-0.01559$ & $-0.01414\pm0.00205$\\
 
\bottomrule
\end{tabular*}
\end{table}

At 10M tokens, pointwise trails Marc by $0.0880$ NLL with cosine decay and $0.0872$ with WSD. At 150M tokens, the differences are $-0.0088$ and $-0.0097$. The endpoint ranking is the same under both schedules (Table~\ref{tab:schedules}). The mean paired difference in the final gaps, WSD minus cosine, is $+0.00061$. With two seeds these results are descriptive. The 225M WSD study differs in model dimensions and training horizon, so the contrast across models does not isolate a scale effect.

\paragraph{Independence from the observer runs.}
We use the uninstrumented Marc runs for every training contrast. The separate seed-22 diagnostic trajectories in Appendix~\ref{app:fixed} have the same initial evaluation losses as their corresponding training runs. Their endpoint differences from those runs are $-0.00032$ at 105M and $-0.00133$ at 225M. We make no assumption of bitwise trajectory reproducibility.

\subsection{Learning-rate search and transfer}\label{app:rates}
We distinguish tuning a baseline from testing one change under a shared training recipe. For each optimizer in Table~\ref{tab:rates}, we screen three peak rates on 105M GPT at $2{,}442$ updates and continue the best two to $12{,}207$ updates. The lower validation NLL at this second checkpoint determines the winner. The screen uses seed 7 and zero weight decay. Each method receives $26{,}856$ updates in total, counting the first stage of each continued run once. The 225M WSD comparison uses the selected rates without a new search. Thus a method may have a better rate at 225M. In particular, Lion selects the smallest tested rate.

\begin{table}[!ht]
\centering\small
\caption{Calibration for the six 225M methods. Peak rates are in units of $10^{-4}$. The middle columns report validation NLL at approximately 100M tokens on 105M GPT. A dash marks elimination at 20M tokens.}
\label{tab:rates}
\begin{tabular*}{.96\linewidth}{@{\extracolsep{\fill}}llrrrr@{}}
\toprule
Method & Low, middle, high & Low & Middle & High & 225M rate\\
\midrule
Marc (fused) & $1,3,9$ & -- & \textbf{4.0118} & 6.0800 & $3$\\
AdamW & $1,3,9$ & -- & \textbf{3.9965} & 4.1426 & $3$\\
8-bit AdamW & $1,3,9$ & -- & \textbf{3.9971} & 4.1011 & $3$\\
Adam-mini & $1,3,9$ & -- & \textbf{4.0498} & 4.2010 & $3$\\
Lion & $1/3,1,3$ & \textbf{3.9861} & 3.9883 & -- & $1/3$\\
Adafactor & $100/3,100,300$ & -- & \textbf{4.0720} & 4.0764 & $100$\\
\bottomrule
\end{tabular*}
\end{table}

The 105M gain comparison uses seeds 7, 22 and 33 on training and validation segments disjoint from the screen. Its base rate matches the winner for fused Marc and AdamW. We did not tune the alternatives individually. The $2\times$ Marc-ref run appears only in the separate clipping study (Table~\ref{tab:app-stress}).

For Pythia-1B, all five methods start with three learning-rate and weight-decay pairs. The best two by validation NLL at 488 updates continue to 1,464 updates. For AdamW, 8-bit AdamW, Adam-mini and Marc the candidates are $(10^{-5},.02)$, $(2\times10^{-5},.01)$ and $(4\times10^{-5},.005)$. For Lion they are $(2.5\times10^{-6},.06)$, $(5\times10^{-6},.03)$ and $(10^{-5},.015)$. Each method selects the smallest tested rate. The 550M comparison uses a separate fixed recipe. We make no claim of equal tuning budgets there.

\subsection{Pythia-1B continued pretraining and downstream evaluation}

Our continued-pretraining benchmark starts from the public Pythia-1B checkpoint (1,011,781,632 parameters) and trains for 5,099 updates at context length 512 with 8,192 predicted tokens per update (41.77M FineWeb-Edu tokens in total). Held-out perplexity is evaluated on the complete validation (3,488,785 tokens) and test (3,266,011 tokens) splits. Learning rates and weight decays were selected via a two-stage screen on a separate seed (seed~7), yielding $(\mathrm{LR},\mathrm{WD})=(10^{-5},0.02)$ for AdamW, Marc, 8-bit AdamW, and Adam-mini, and $(2.5\times10^{-6},0.06)$ for Lion. All runs use BF16 forward/backward computation, FP32 master parameters, and global gradient-norm clipping at $1.0$ (curves in Figure~\ref{fig:pythia1b}).

Table~\ref{tab:cpt-seeds} lists individual seed-33 and seed-44 endpoints in perplexity alongside memory and runtime accounting. Across both seeds, Marc matches fused AdamW to within $0.007$ validation perplexity and $0.006$ test perplexity while reducing peak allocated memory by $3.76$\,GiB and finishing slightly faster in pure training wall-clock time. By contrast, Adam-mini and Lion have validation perplexities of $16.552$ and $16.750$ perplexity despite using essentially identical optimizer state ($\approx 4.0$\,B/param). Table~\ref{tab:pythia-downstream} evaluates the resulting checkpoints zero-shot across six standard benchmarks (two-seed means via \texttt{lm-eval}): Marc ($58.76\%$) matches AdamW ($58.78\%$) and Adam-mini ($58.78\%$), edges out 8-bit AdamW ($58.70\%$), and clearly outperforms Lion ($58.14\%$).

\begin{table}[!ht]
\centering\small
\caption{Pythia-1B continued pretraining endpoints by seed (full held-out perplexity $\downarrow$, persistent optimizer state in B/param, peak allocated VRAM in GiB, and pure training time in minutes).}
\label{tab:cpt-seeds}
\begin{tabular}{lrrrrrr}\toprule
Method & Seed & Val PPL$\downarrow$ & Test PPL$\downarrow$ & State (B/p) & Peak (GiB) & Train (min)\\\midrule
AdamW & 33 & 16.441 & 15.969 & 8.000 & 17.10 & 162.1\\
AdamW & 44 & 16.441 & 15.967 & 8.000 & 17.10 & 161.2\\
\textbf{Marc (Ours)} & 33 & 16.448 & 15.974 & 4.009 & 13.34 & 159.1\\
\textbf{Marc (Ours)} & 44 & 16.447 & 15.973 & 4.009 & 13.34 & 158.3\\
AdamW 8-bit & 33 & 16.447 & 15.975 & 2.032 & 11.48 & 161.3\\
AdamW 8-bit & 44 & 16.447 & 15.973 & 2.032 & 11.48 & 161.9\\
Adam-mini & 33 & 16.554 & 16.082 & 4.003 & 13.33 & 162.3\\
Adam-mini & 44 & 16.550 & 16.075 & 4.003 & 13.33 & 162.5\\
Lion & 33 & 16.749 & 16.262 & 4.000 & 13.33 & 164.0\\
Lion & 44 & 16.752 & 16.258 & 4.000 & 13.33 & 164.6\\
\bottomrule
\end{tabular}
\end{table}

\begin{table}[!ht]
\centering\small
\caption{Pythia-1B 0-shot downstream accuracy (\%, two-seed means) before (Base) and after continued pretraining.}
\label{tab:pythia-downstream}
\begin{tabular}{lrrrrrrr}\toprule
Method & ARC-E & HellaS. & LAMBADA & PIQA & SciQ & WinoG. & \textbf{Avg-6}$\uparrow$\\\midrule
Base (pre-CPT) & 49.24 & 47.11 & 55.93 & 69.48 & 75.90 & 52.80 & 58.41\\
AdamW & 50.42 & 47.01 & 55.86 & \textbf{70.62} & 76.10 & \textbf{52.68} & \textbf{58.78}\\
Adam-mini & 50.42 & 47.01 & \textbf{56.03} & 70.32 & \textbf{76.55} & 52.33 & \textbf{58.78}\\
\textbf{Marc (Ours)} & \textbf{50.48} & 47.06 & 55.78 & 70.38 & 76.20 & 52.64 & 58.76\\
AdamW 8-bit & 50.40 & \textbf{47.08} & 55.78 & 70.54 & 76.05 & 52.37 & 58.70\\
Lion & 50.36 & 46.44 & 54.61 & 70.10 & 76.50 & 50.83 & 58.14\\
\bottomrule
\end{tabular}
\end{table}

\subsection{550M language pretraining and downstream evaluation}\label{app:550}
We train a 27-layer GPT with width 1280 and 16 heads for 1B FineWeb-Edu tokens (seed~22). Full-run peak allocation is $8.59$~GiB for Marc and $10.70$~GiB for AdamW. Training trajectories, isolated throughput/memory measurements, and all eight zero-shot downstream tasks are reported in Figure~\ref{fig:550m} and Table~\ref{tab:550m-downstream}. The high perplexities of Lion and Adam-mini apply to this shared transfer recipe and do not establish instability under independent hyperparameter tuning.

\subsection{225M WSD pretraining and Vision Transformer protocols}\label{app:vision}
\begin{figure}[!ht]
\centering
\includegraphics[width=0.95\linewidth]{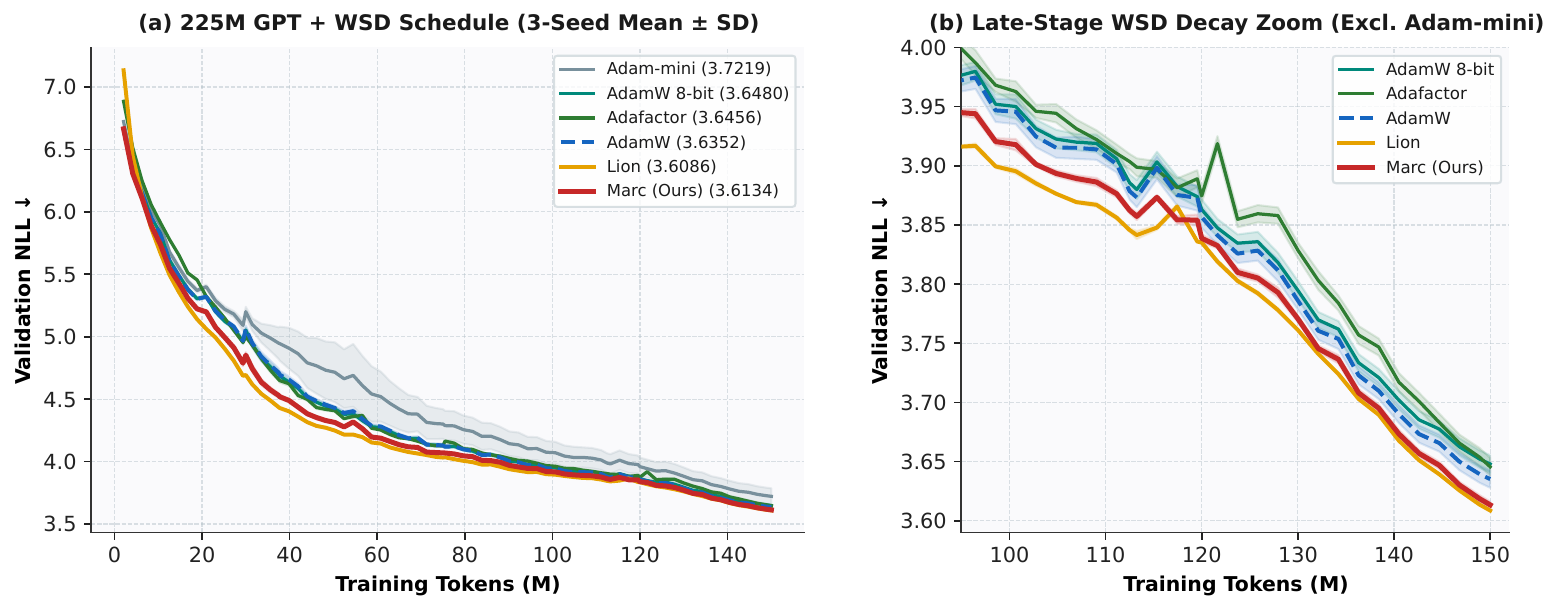}
\caption{225M GPT pretraining under a WSD schedule (150M tokens, three-seed mean $\pm$ SD). (a) Full validation NLL trajectories across six optimizers. (b) The final decay phase, expanded for the five methods with the lowest endpoint NLL.}
\label{fig:app-225m}
\end{figure}

To test Marc under modern Warmup--Stable--Decay (WSD) schedules, we train a Pre-LN GPT in the 225M class (231.3M parameters including embeddings) with 17 layers, width 1024, 16 attention heads and a 16,384-token FineWeb-Edu BPE vocabulary from scratch for 150M tokens across three seeds (22, 33, 44). The schedule uses a 3\% linear warmup, a 77\% constant plateau, and a 20\% linear decay down to 10\% of peak LR. Figure~\ref{fig:app-225m} displays the three-seed mean $\pm$ SD validation NLL trajectories over the plateau and decay phases.

\begin{figure}[!ht]
\centering
\includegraphics[width=0.95\linewidth]{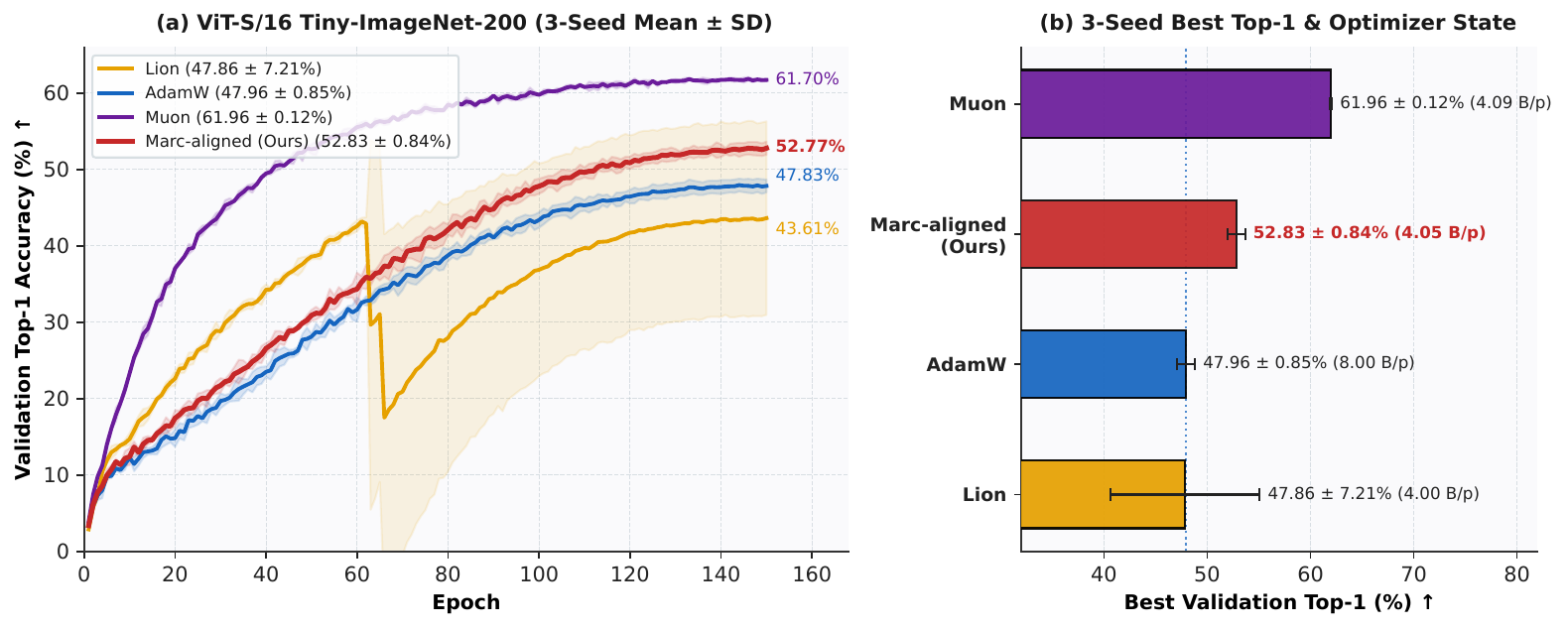}
\caption{ViT-S/16 on Tiny-ImageNet-200 ($224\times224$, 150 epochs, three-seed mean $\pm$ SD). (a) Validation top-1 trajectories; Marc-aligned maintains a tight, consistent margin over AdamW ($+4.87$ pp) and avoids Lion's mid-training collapse on seeds 33 and 44. (b) Three-seed best top-1 accuracy and persistent optimizer state.}
\label{fig:app-vit16}
\end{figure}

For vision classification, we evaluate two scales from scratch using strong standard ViT regularization (RandAugment, Mixup, CutMix, label smoothing $0.1$, drop path $0.1$, 15-epoch warmup, cosine decay to $1\%$ peak LR over 150 epochs). On Tiny-ImageNet-200 ($224\times224$, 100k training / 10k validation images, 200 classes) across three paired seeds (22, 33, 44), ViT-S/16 (21.7M parameters, 12 blocks, width 384, 6 heads) shows a sustained $+4.87$-point advantage for Marc-aligned ($52.83\pm0.84\%$) over AdamW ($47.96\pm0.85\%$) and a $+4.97$-point advantage over Lion ($47.86\pm7.21\%$), which suffers mid-training instability on seeds 33 and 44 (Figure~\ref{fig:app-vit16}). On CIFAR-100 ($32\times32$, 45k train / 5k val / 10k test), ViT-S/4 confirms this trend across three paired seeds (Table~\ref{tab:vit-seeds}): Marc improves over AdamW by $+3.90$ points under the shared recipe ($\mathrm{LR}=10^{-3}, \mathrm{WD}=0.05$) and reaches $62.70\pm2.04\%$ under the decay-aligned recipe ($\mathrm{WD}=0.09$), avoiding Lion's severe seed-44 collapse ($35.65\%$).

\begin{table}[!ht]
\centering\small
\caption{ViT-S/4 test top-1 accuracy (\%) on CIFAR-100 across three paired seeds.}
\label{tab:vit-seeds}
\begin{tabular}{lrrrrr}\toprule
Method & Seed 22 & Seed 33 & Seed 44 & Mean $\pm$ SD & State (B/p)\\\midrule
AdamW & 57.70 & 54.35 & 56.01 & 56.02 $\pm$ 1.68 & 8.00\\
\textbf{Marc-default} & 62.00 & 57.29 & 60.47 & 59.92 $\pm$ 2.40 & 4.05\\
Lion & 64.02 & \textbf{61.29} & 35.65 & 53.65 $\pm$ 15.65 & 4.00\\
\textbf{Marc-aligned} & \textbf{64.73} & 60.66 & \textbf{62.71} & \textbf{62.70 $\pm$ 2.04} & 4.05\\
\bottomrule
\end{tabular}
\end{table}

\paragraph{Reference implementation and sensitivity to the training regime.}
The CIFAR-100 component study uses a PyTorch implementation with the same decay as Marc-aligned. Its three-seed reference top-1 scores are $65.69,62.61,64.15$ percent. The direct total-scale variant scores $59.50,57.21,59.33$, and removing clipping gives $64.62,61.87,63.63$. For seed 22 alone, replacing the gain with a coordinatewise reciprocal gives $63.88$ and removing global mixing gives $64.98$. The coordinatewise variant also changes the vector branch and does not match the nominal residual budget. Direct total-scale factorization uses a coordinate floor at $B^2$. These are interventions on implemented rules, not isolated tests of a minimax identity.

\begin{figure}[!ht]
\centering
\includegraphics[width=0.82\textwidth]{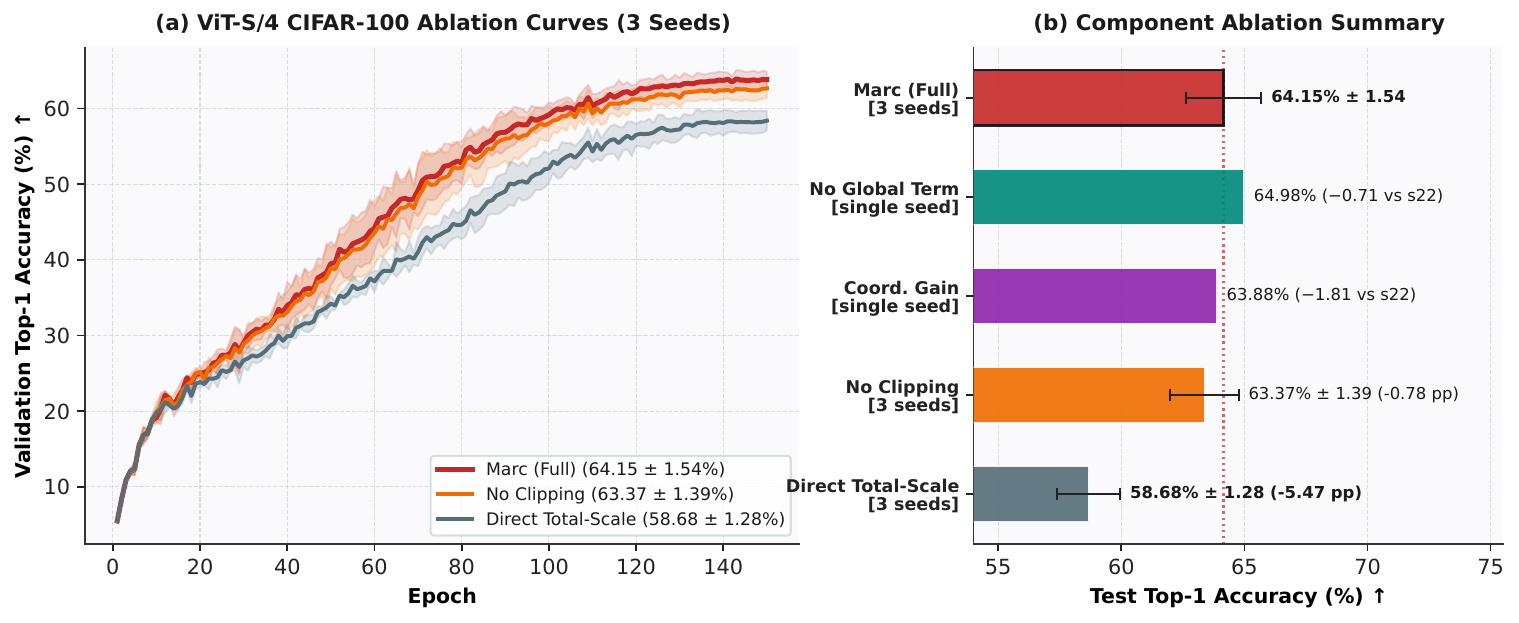}

\caption{ViT-S/4 on CIFAR-100. The component study uses the reference implementation with weight decay $0.09$. Three seeds were run for the full reference, direct total-scale factorization and removal of clipping. The two gain checks use only seed 22 and should be compared with the paired $65.69\%$ reference.}
\label{fig:vit-ablation}
\end{figure}

A separate 105M cosine-decay run on 300M tokens illustrates a limitation. At seed 22, the final validation NLL was $3.52362$ for Marc's reference implementation, $3.50884$ for direct total-scale normalization and $3.51010$ for the coordinatewise variant. These independent trajectories are distinct from the common-history reconstruction comparison in Figure~\ref{fig:residual-vs-v}. Smaller reconstruction error does not by itself rank independently trained models.

\subsection{Cross-scale implementation speed, memory capacity, and stress tests}
\begin{figure}[!ht]
\centering
\includegraphics[width=.82\linewidth]{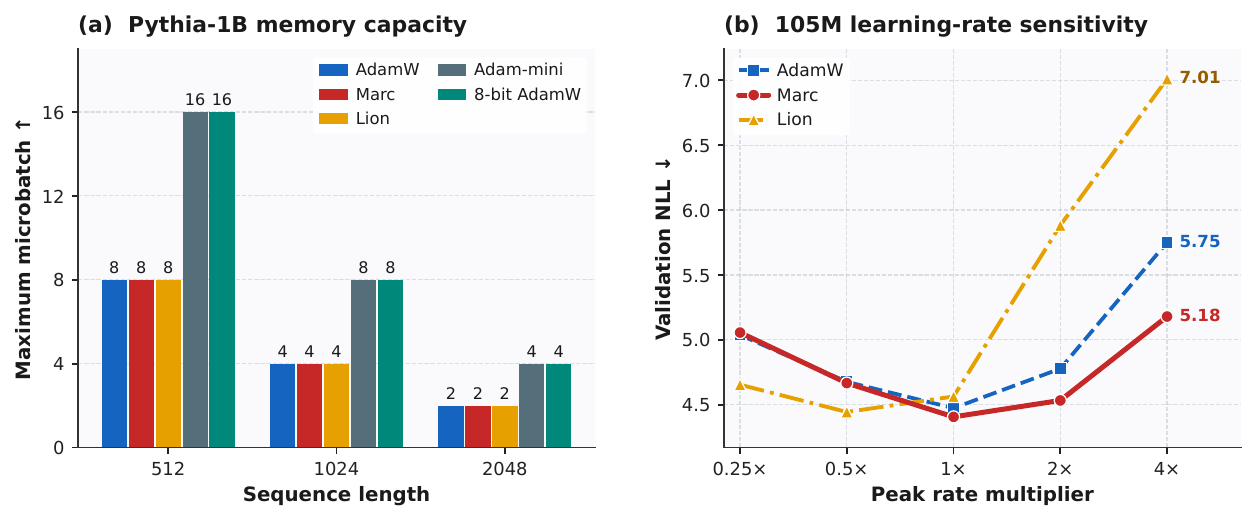}
\caption{Largest feasible Pythia-1B micro-batch by sequence length (left) and validation NLL for 105M GPT at 50M tokens across peak learning rates from $0.25\times$ to $4\times$ (right).}
\label{fig:app-cap-lr}
\end{figure}

Table~\ref{tab:speed-all} uses independent processes and rotates the order of methods. At 550M, Marc saves 20.61\,ms per optimizer call compared with fused AdamW, while the full step shortens by 15.1\,ms. Optimizer latency alone overstates the throughput benefit. Figure~\ref{fig:app-cap-lr} reports capacity and a separate learning-rate sweep. In the 105M component study (Table~\ref{tab:app-stress}), removing clipping increases perplexity at $4\times$ from 169.1 to 498.6, whereas the direct total-scale variant reaches 164.8. The other rows vary one hyperparameter at a time (OFAT), batch size or schedule.

\begin{table}[!ht]
\centering\small
\caption{Isolated implementation speed and memory benchmarks across model scales (independent processes, 200 steady-state steps after 30 warmup steps).}
\label{tab:speed-all}
\begin{tabular}{llrrrr}\toprule
Scale & Implementation & Opt.\ ms$\downarrow$ & Step ms$\downarrow$ & Tok/s$\uparrow$ & Peak GiB$\downarrow$\\\midrule
105M ($n=5$) & \textbf{Marc (1-pass Triton)} & 10.38 $\pm$ 0.17 & 132.2 & 61,952 & \textbf{5.29}\\
105M ($n=5$) & Marc (multi-pass) & 13.06 $\pm$ 0.60 & 134.9 & 60,731 & 5.30\\
105M ($n=5$) & Marc (PyTorch ref) & 46.75 $\pm$ 0.77 & 168.4 & 48,643 & 5.29\\
105M ($n=5$) & Fused AdamW & \textbf{7.70 $\pm$ 0.01} & \textbf{129.8} & \textbf{63,126} & 5.68\\\midrule
550M ($n=3$) & \textbf{Marc (1-pass Triton)} & \textbf{17.45 $\pm$ 0.17} & \textbf{896.0} & \textbf{9,143} & 7.69\\
550M ($n=3$) & Marc (multi-pass) & 22.95 $\pm$ 0.16 & 903.6 & 9,066 & 7.70\\
550M ($n=3$) & Marc (PyTorch ref) & 172.43 $\pm$ 2.04 & 1055.1 & 7,765 & \textbf{7.65}\\
550M ($n=3$) & Fused AdamW & 38.06 $\pm$ 0.08 & 911.1 & 8,991 & 9.80\\
550M ($n=3$) & Muon & 358.93 $\pm$ 0.05 & 1238.0 & 6,617 & 7.76\\\midrule
Pythia-1B ($n=5$) & \textbf{Marc (1-pass Triton)} & \textbf{27.16 $\pm$ 0.00} & \textbf{1483.0} & \textbf{5,524} & \textbf{13.95}\\
Pythia-1B ($n=5$) & Marc (multi-pass) & 38.38 $\pm$ 0.00 & 1492.8 & 5,488 & 14.01\\
Pythia-1B ($n=5$) & Marc (PyTorch ref) & 286.77 $\pm$ 1.06 & 1741.4 & 4,704 & 15.24\\
Pythia-1B ($n=5$) & Fused AdamW & 67.83 $\pm$ 0.06 & 1521.7 & 5,384 & 17.72\\
\bottomrule
\end{tabular}
\end{table}

\begin{table}[!ht]
\centering\small
\caption{Controlled 105M GPT (50M tokens) diagnostics: high-LR ablation stress test, OFAT hyperparameter sensitivity ($\alpha,\rho,\tau$), batch-size scaling, and WSD schedule comparison (validation PPL $\downarrow$).}
\label{tab:app-stress}
\begin{tabular}{llrr}\toprule
Study & Variant & Val NLL$\downarrow$ & Val PPL$\downarrow$\\\midrule
High-LR Stress ($1\times / 2\times / 4\times$) & \textbf{Marc (Full)} & 4.411 / 4.535 / 5.130 & 82.3 / 93.3 / 169.1\\
High-LR Stress ($1\times / 2\times / 4\times$) & Direct Total-Scale & 4.409 / 4.561 / 5.105 & 82.2 / 95.7 / 164.8\\
High-LR Stress ($1\times / 2\times / 4\times$) & No Clipping (51nc) & 4.417 / 4.733 / \textbf{6.212} & 82.9 / 113.6 / \textbf{498.6}\\\midrule
OFAT Hyperparameters & $\alpha=0.25$ / $0.75$ & 4.417 / 4.397 & 82.9 / 81.2\\
OFAT Hyperparameters & $\rho=0.99$ & 4.448 & 85.5\\
OFAT Hyperparameters & $\tau=1$ / $\tau=4$ & 4.429 / 4.399 & 83.8 / 81.4\\\midrule
Batch Size (tokens/step) & Marc ($4{,}096$ / $16{,}384$) & 4.355 / 4.623 & 77.9 / 101.8\\\midrule
105M WSD Schedule & \textbf{Marc} / AdamW / Lion & \textbf{4.235} / 4.313 / 4.391 & \textbf{69.0} / 74.7 / 80.7\\
\bottomrule
\end{tabular}
\end{table}

\newpage
\subsection{Transfer to other optimizers}\label{app:extensions}

\begin{figure}[!ht]
\centering
\includegraphics[width=.89\linewidth]{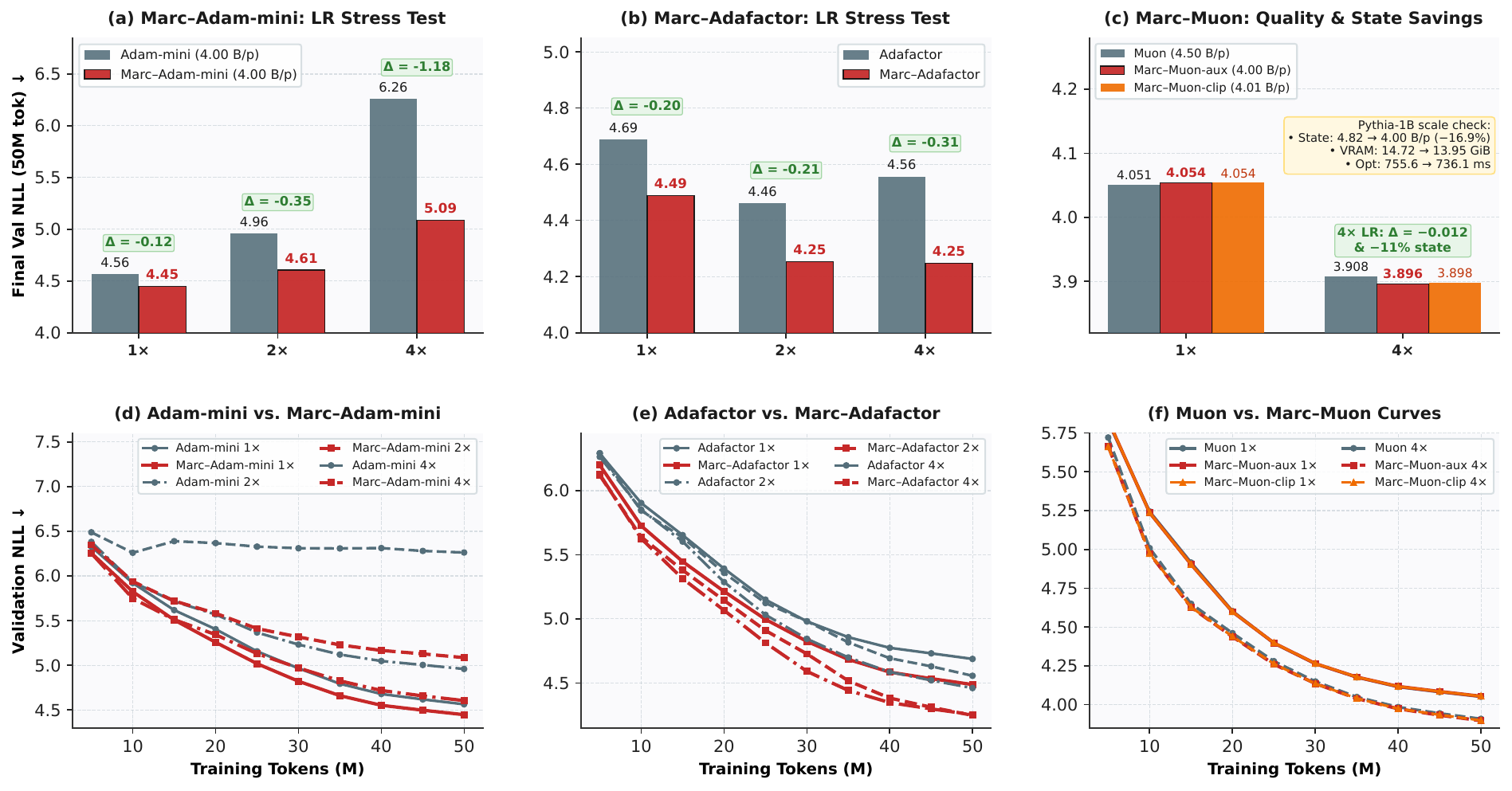}
\caption{105M GPT validation NLL at 50M tokens (top) and during training (bottom). The inset covers Pythia-1B.}
\label{fig:app-ext}
\end{figure}

Figure~\ref{fig:app-ext} and Table~\ref{tab:app-ext} compare three extensions. The two 550M endpoints use different horizons. Marc--Adam-mini preserves the baseline state size. Marc--Adafactor adds dense momentum to factored residuals at four extra bytes per parameter and retains the RMS cap and relative step. Marc--Muon replaces auxiliary AdamW (\texttt{-aux}), saving $0.77$\,GiB on Pythia-1B. The \texttt{-clip} variant also clips a correction on hidden matrices.

\begin{table}[!ht]
\centering\small
\caption{Validation perplexity at 50M tokens on 105M GPT, with additional measurements in the last column.}
\label{tab:app-ext}
\begin{tabular}{lrrrrl}\toprule
Method & $1\times$ PPL$\downarrow$ & $2\times$ PPL$\downarrow$ & $4\times$ PPL$\downarrow$ & State (B/p) & Additional measurements\\\midrule
Adam-mini & 95.95 & 142.49 & 524.48 & 4.004 & 550M at 1B tokens (460.6 PPL)\\
\textbf{Marc--Adam-mini} & \textbf{85.41} & \textbf{100.00} & \textbf{161.75} & 4.004 & 550M at 50M tokens (87.7 PPL)\\\midrule
Adafactor & 108.60 & 86.52 & 95.23 & 0.008 & Degrades at $4\times$ LR\\
\textbf{Marc--Adafactor} & \textbf{88.93} & \textbf{70.36} & \textbf{69.92} & 4.008 & Monotonic improvement at $4\times$ LR\\\midrule
Muon & \textbf{57.43} & -- & 49.80 & 4.496 & Pythia-1B: 4.82 B/p, 14.72 GiB, 755.6 ms\\
\textbf{Marc--Muon-aux} & 57.61 & -- & \textbf{49.22} & \textbf{4.004} & Pythia-1B: \textbf{4.00 B/p, 13.95 GiB, 736.1 ms}\\
\textbf{Marc--Muon-clip} & 57.62 & -- & 49.30 & 4.010 & Matches \texttt{-aux} at $4\times$ LR\\
\bottomrule
\end{tabular}
\end{table}

\end{document}